\documentclass[pdflatex,sn-vancouver,Numbered]{sn-jnl}

\usepackage{graphicx}
\usepackage{multirow}
\usepackage{amsmath,amssymb,amsfonts}
\usepackage{xcolor}
\usepackage{textcomp}
\usepackage{manyfoot}
\usepackage{booktabs}
\usepackage{array}
\newcommand{\tabnote}[1]{\footnotetext{#1}}
\usepackage{xurl}                            
\usepackage{xr}                              
\usepackage{refcount}
\usepackage{placeins}                        
\graphicspath{{figures/}}

\makeatletter
\newcommand{\suppref}[2]{%
  \@ifundefined{r@#1}{#2}{%
    \edef\supp@got{\getrefnumber{#1}}\edef\supp@want{#2}%
    \ifx\supp@got\supp@want\else
      \PackageWarning{suppref}{#1 is \supp@got\space but fallback says #2}%
    \fi
    \ref{#1}}}
\makeatother

\begin{document}

\title[Enzyme function prediction under entry-disjoint evaluation]{EnzymeForge: Enzyme Function Prediction Under Entry-Disjoint Evaluation}

\author[1]{Han Le Hoang Ngoc}
\author[1]{Hieu Nguyen Van}
\author*[2]{Truong-Son Hy}\email{thy@uab.edu}

\affil[1]{\orgdiv{Information Technology Faculty}, \orgname{Danang University of Science and Technology}, \orgaddress{\city{Da Nang}, \country{Vietnam}}}
\affil*[2]{\orgdiv{Department of Computer Science}, \orgname{University of Alabama at Birmingham}, \orgaddress{\city{Birmingham}, \state{AL}, \country{USA}}}

\abstract{%
\textbf{Background:} Computational enzyme function prediction annotates protein sequences that lack experimental characterization, but on standard benchmarks,
    most test enzymes have a close homolog in the training data, so accuracy may overstate performance on novel enzymes.

\textbf{Results:} We describe MechSplit, a
    benchmark of 34{,}644 enzymes from 1{,}003 Mechanism and Catalytic Site
    Atlas entries, assigning whole entries to training or test. Only
    10.0\% of its 6{,}309 test proteins retain a full-length training homolog,
    against 83.2\% on the standard split, and retrained on MechSplit, a leading method (CLEAN) falls from 0.951 on the standard split to 0.372 first-level accuracy (means of four training runs). We evaluate
    EnzymeForge, a multimodal classifier that combines protein language model
    embeddings, structure, cofactor context and a predicted active-site feature,
    using paired intervals combining class resampling with run-to-run training variance. On MechSplit the best configuration exceeds CLEAN's four-run mean by 10.84 percentage points at the first level (95\% interval 2.15 to 19.53), and four configurations that share an autoregressive hierarchical output head exceed it at the second level; these intervals are not corrected for the 66 comparisons made, and the configurations were selected on the test set. Among component effects, the one resolved is that output head, which raises second-level accuracy over a flat head by 6.65 points (0.73 to 12.56), but not first-level accuracy. A control using only the language model embedding with that head is not separable from two of three multimodal configurations, so we find no resolved benefit from structure or cofactor inputs, and an
    active-site contribution remains unresolved. On the standard benchmark the
    classifier matches CLEAN. Of 66 comparisons, seven exclude zero.

\textbf{Conclusions:} For annotating pathogen and gut-microbiome enzymes, which often lack close homologs, entry-disjoint evaluation and a hierarchical output head are the findings that withstand scrutiny.
Our source code is publicly available at: \url{https://github.com/HySonLab/EnzymeML}.
}


\maketitle

\section{Background}

Accurate assignment of Enzyme Commission (EC) numbers underpins genome
annotation, metabolic reconstruction and biocatalyst discovery~\cite{webb1992enzyme}.
Of the about 246 million records in UniProtKB (release 2024\_04)~\cite{uniprot2025uc}, fewer than 0.5\%
carry experimentally validated EC annotations, and metagenomics and
\textit{de novo} protein design widen the gap.

Many enzymes in pathogen and gut-microbiome genomes have no experimentally assigned function: about one third of bacterial protein-coding genes cannot be annotated with a function~\cite{price2018uc}. Annotation transferred by homology can be wrong: misannotation is documented in enzyme superfamilies~\cite{schnoes2009uc}, and at least 78\% of sequences in one EC class were judged misannotated~\cite{rembeza2021uc}. Sequence-based EC prediction can rank candidate catalytic classes for such genes and so prioritize assays. Its performance on sequences distant from the training data is the stated focus of the CARE benchmark~\cite{yang2024care}, and language-model predictors can outperform BLASTp when the training set lacks homologs, although BLASTp remains competitive overall~\cite{capela2025uc}. EC prediction does not confirm activity, substrate specificity or essentiality.

Recent predictors treat EC prediction as retrieval or multimodal learning.
CLEAN~\cite{yu2023enzyme} trains a contrastive encoder and assigns labels by
nearest-prototype retrieval; ProTrek~\cite{su2024protrek} and
GearNet~\cite{zhang2023protein} add multimodal and structural information.
Under a standard split a retrained CLEAN reaches near-perfect first-level accuracy (Table~\ref{tab:standard}), which seems to leave little room for improvement.

Such figures may be optimistic. Random or sequence-identity splits can place
enzymes with the same catalytic mechanism in both training and test sets, so a
model can succeed by memorizing mechanistic motifs. Two PLP-dependent
aminotransferases from different fold types (I and IV) can share
$<$30\% sequence identity yet catalyze the same half-reaction, and under a 40\%
identity cutoff both fall in the same partition. We call this \emph{mechanism
leakage}. MechSplit addresses it at the level of curated M-CSA entries: it keeps
whole entries on one side of the split, which is a proxy for mechanistic
similarity and not a measure of it (Methods). A related
question is whether cofactor identity, essential for catalytic
specificity in many classes~\cite{fischer2010ebi}, helps when supplied as an
explicit input rather than left latent in sequence or structure.

This paper is a benchmark and analysis study, and we do not claim general superiority over CLEAN. Our contributions are:
\begin{enumerate}
\item \textbf{An entry-disjoint benchmark.} MechSplit assigns whole
M-CSA~\cite{ribeiro2018mechanism} entries to training or test. We report homology
statistics for the partition; the split is released as a fixed artifact with a
validation script, not as a build that can be rerun (Methods). Retrained under this partition, CLEAN loses more than half of its
standard-split first-level accuracy.
\item \textbf{A controlled component evaluation.} We study EnzymeForge, a
multimodal model fusing sequence (ESM-2 650M~\cite{lin2023evolutionary}),
structure (GearNet~\cite{zhang2023protein}) and cofactor
(AlphaFill~\cite{hekkelman2023alphafill}) features, plus ForgeAS, an active-site
predictor used as a fourth modality. The hierarchical autoregressive (AR) output head is the
one resolved component gain, at the second EC level only; structure, gating, the
cofactor stream and ForgeAS remain unresolved.
\item \textbf{Controls.} Sequence-only, ESM-2 kNN and BLASTp top-hit transfer
baselines place the model gains in context.
\end{enumerate}

\subsection{Related work}

\textbf{Sequence and structure models.}
Protein language models such as ESM-2~\cite{lin2023evolutionary} and
ProtTrans~\cite{elnaggar2022prottrans} supply the sequence encoders for most
recent predictors, after earlier feature-based and deep-learning methods
(ECPred~\cite{dalkiran2018ecpred}, DEEPre~\cite{li2018deepre},
ProteInfer~\cite{sanderson2023proteinfer}). CLEAN-Contact adds
predicted contact maps to CLEAN~\cite{yu2024cleancontact}, and HIT-EC~\cite{chen2026hitec}
applies a hierarchical interpretable transformer. MAPred~\cite{rong2025mapred}
predicts EC digits sequentially, the closest precedent for our autoregressive
head, which uses a parent-conditioned cascade. Foundation and structure-aware
language models include ESM3~\cite{hayes2024esm3},
ProstT5~\cite{heinzinger2024prostt5} and S-PLM~\cite{wu2025splm}. Structural
approaches use graph networks on contact maps (DeepFRI~\cite{gligorijevic2021deepfri}),
local 3D descriptors (TopEC~\cite{vanderweg2025topec}), domain-guided attention
(DPFunc~\cite{wang2024dpfunc}) or the 3Di alphabet of
Foldseek~\cite{vanKempen2024foldseek}. We use ESM-2 650M and
GearNet~\cite{zhang2023protein} as encoders and do not contribute a new backbone.

\textbf{Catalytic context.}
Ligand information has long been used for function prediction; COFACTOR~\cite{zhang2017cofactor}
matches ligand-binding sites against templates. EnzymeForge instead supplies
AlphaFill~\cite{hekkelman2023alphafill} cofactor descriptors as a per-residue
input.
Active-site and reaction-aware models include EasIFA~\cite{wang2024easifa},
EnzymeCAGE~\cite{wang2026enzymecage}, SCREEN~\cite{pan2024screen} and
Squidly~\cite{riegs2025squidly}. ForgeAS borrows its design from Squidly (frozen
ESM-2, contrastive learning) and SCREEN (EC-level triplet loss), and
ProTrek~\cite{su2024protrek} motivates our multimodal fusion.

\textbf{Benchmarks.}
The CLEAN benchmark~\cite{yu2023enzyme} splits by random assignment or
annotation date, so most test EC classes appear in training.
CARE~\cite{yang2024care} offers multi-protocol splits (sequence identity,
taxonomy, time), and ReactZyme~\cite{hua2024reactzyme} stratifies by reaction.
MechSplit partitions whole M-CSA~\cite{ribeiro2018mechanism} entries, so that
test enzymes come from curated entries absent from training, where the other
benchmarks split by sequence identity, taxonomy, time or reaction.
\section{Methods}

\subsection{MechSplit benchmark protocol}

We constructed MechSplit in three steps.
\textbf{(i)~Mechanism annotation.} Each enzyme was mapped via its EC number to a
catalytic mechanism entry in M-CSA~\cite{ribeiro2018mechanism} (1{,}003 entries,
retrieved 2026-04-02; the download records no database version, so we cite the
access date). The mapping records an EC-number match for every link and no
residue-level criterion; active-site residues are carried as payload only.
\textbf{(ii)~Splitting.} Each M-CSA entry was assigned in its entirety to the
training or the test partition (the shipped artifact records 1{,}002 assigned
entries: 802 train, 200 test), so that no two enzymes sharing an entry fall in
different partitions; a validation set is held out from the training partition.
A Rhea~\cite{lombardot2019rhea}/DRFP~\cite{probst2022reaction}
reaction-similarity tier is implemented in the released code but was not used to
build the published benchmark (Supplementary Information, Section~\suppref{sec:supp_mechsplit}{S1}).
\textbf{(iii)~Resulting dataset.} MechSplit contains 34{,}644 enzymes, with
6{,}309 test proteins across 293 test EC classes. Train and test are disjoint at
the level of M-CSA entries. This is not a measure of mechanistic similarity:
because linkage is by EC number, two entries with similar
chemistry can fall in different partitions. 256 of the 293 test EC classes are
entirely unseen in training and the remaining 37 recur only under distinct
mechanisms (5.9\% of test proteins), so exact-match accuracy is near-zero by
construction and evaluation must be hierarchical.

\textbf{Provenance of the partition.} The script that originally drew the
802/200 entry partition was not preserved. The repository holds the resulting
partition (\path{mechsplit.pkl} and the derived ID lists under
\path{enzymeforge_v2/ablation/ids/}) and code that expands or filters it, but no
code that regenerates it from M-CSA with a recorded random seed. The split is
therefore released as a fixed artifact that can be audited and reused, not as a
procedure that can be rerun, and we have not re-derived it independently.

\textbf{Training-set asymmetry.} The entry-disjoint partition contains 28{,}335
training proteins, but the shipped MechSplit training list is its intersection
with a 30\%-identity-filtered set, i.e.\ 25{,}923 proteins; the standard-split
list is the full 74{,}487 non-test CLEAN records with no identity filter. The
two splits are therefore not matched on training-set construction. The asymmetry
makes MechSplit harder, not easier (Supplementary Information, Section~\suppref{sec:supp_mechsplit}{S1}).

\subsection{Cofactor feature extraction}

Cofactor identities come from AlphaFill~\cite{hekkelman2023alphafill}, which
copies ligand coordinates from sequence-matched experimental structures onto
AlphaFold models. All transplanted ligands contribute: the curated list of 20
cofactor and metal-ion types governs the type block only, not which ligands
are retained. Cofactor context enters the model as a
\emph{per-residue} 21-dimensional descriptor: dimension~0 is the distance from
the residue's C$\alpha$ to the nearest atom of any transplanted ligand
(every \texttt{HETATM} record, hydrogens included),
normalized by a 20~\AA{} cutoff and clipped to $[0,1]$, and dimensions 1--20
one-hot encode the type of that nearest ligand when it is one of the 20
curated types and are zero otherwise (Supplementary Information, Section~\suppref{sec:supp_cofactor_desc}{S3}). Enzymes with no AlphaFill cofactor
(${\sim}$8\% of the dataset) receive an identically-zero descriptor; the model
has no dedicated no-cofactor parameter.

\subsection{Model overview}

\begin{figure}[!tp]
  \centering
  \includegraphics[width=0.92\textwidth]{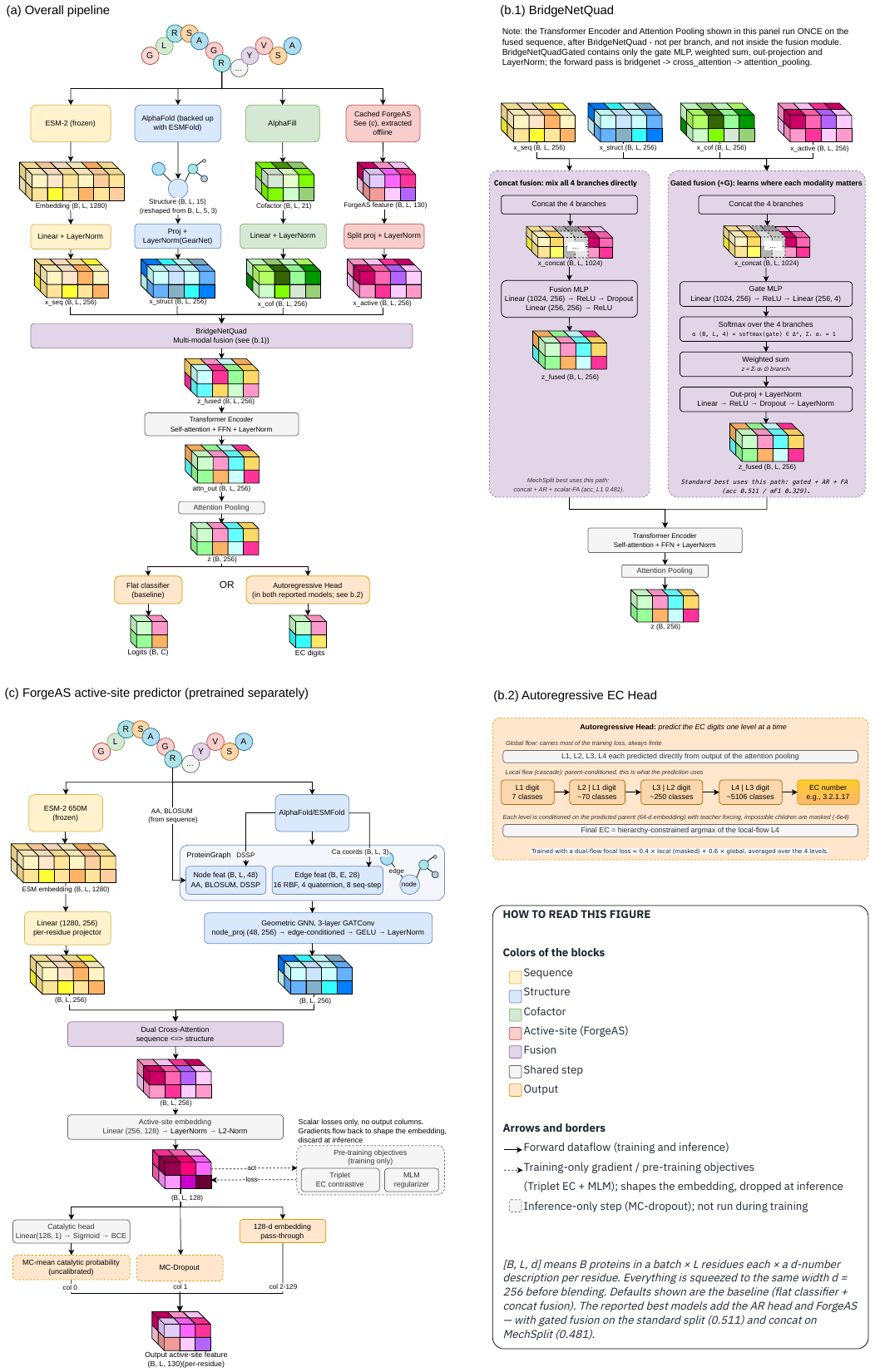}
  \caption{\textbf{EnzymeForge architecture.}
  \textbf{(a)} Four \emph{per-residue} streams---sequence (frozen ESM-2 650M,
  1280-d), structure (GearNet on the C$\alpha$ contact graph), cofactor
  (AlphaFill 21-d) and active site (cached ForgeAS, 130-d)---are each projected
  to $d{=}256$, LayerNorm-normalized, fused by BridgeNetQuad, passed through a
  self-attention encoder and a learned-query attention pooling to
  $\mathbf{z}$, then a flat or autoregressive EC head.
  \textbf{(b.1)} Fusion variants: concat, and gated ($+$G), which learns a
  per-residue softmax gate $\boldsymbol{\pi}\!\in\!\mathbb{R}^{L\times4}$ over
  the branches (a softmax over branches, not independent sigmoids). 
  \textbf{(b.2)} The autoregressive head factorizes
  $p(\mathrm{EC})=p(l_1\mid\mathbf{z})\prod_k p(l_k\mid l_{k-1},\mathbf{z})$; a
  parallel global flow predicts all four levels independently and carries 0.6
  of the loss.
  \textbf{(c)} ForgeAS, pretrained separately: frozen ESM-2 and a geometric GNN
  fused by dual cross-attention; its 130-d output is
  $[\hat p;\sigma;\mathbf{e}]$ (MC-dropout mean catalytic probability,
  uncertainty, embedding) and is cached offline.}
  \label{fig:architecture}
\end{figure}

EnzymeForge combines four residue-level feature streams
(Fig.~\ref{fig:architecture}); Fig.~\ref{fig:architecture} gives each stream's tensor dimensions.
\textbf{Sequence:} frozen ESM-2 650M~\cite{lin2023evolutionary} embeddings.
\textbf{Structure:} backbone coordinates from AlphaFold
DB~\cite{jumper2021alphafold,varadi2022alphafolddb}, with ESMFold~\cite{lin2023evolutionary}
predictions for proteins lacking an AlphaFold model, encoded by a
GearNet~\cite{zhang2023protein} message-passing layer on the C$\alpha$ contact
graph. Structure provenance is not uniform across test sets: 154 of the 541
standard-split test proteins (the entire 149-protein Price set and 5~NEW-392
proteins) are ESMFold predictions, so 28.5\% of that test set is evaluated on
predicted structure (Supplementary Information, Section~\suppref{sec:supp_provenance}{S6}).
\textbf{Cofactor:} the descriptor above, linearly projected.
\textbf{Active site:} per-residue features from ForgeAS, below.
Each stream is projected to $d{=}256$ and LayerNorm-normalized, then fused per
residue by BridgeNetQuad in a \emph{concat} variant (concatenation followed by
an MLP) or a \emph{gated} variant, in which a per-residue softmax over the four
streams weights their sum:
\begin{equation}
  \begin{split}
  \boldsymbol{\pi} &= \mathrm{softmax}\bigl(\text{MLP}([\mathbf{H}_1;\dots;\mathbf{H}_4])\bigr),\\
  \tilde{\mathbf{Z}} &= \text{LN}\Bigl(\text{FFN}\bigl(\textstyle\sum_{i=1}^{4}\pi_i\,\mathbf{H}_i\bigr)\Bigr)
  \end{split}
  \label{eq:gated}
\end{equation}
where $\mathbf{H}_i$ is the stream-$i$ token. The two variants are ablated
separately. A transformer
encoder layer~\cite{vaswani2017attention} and learned-query attention pooling
then reduce the fused tokens to one protein vector $\mathbf{z}$.

%
%

\textbf{ForgeAS.} ForgeAS is a per-residue active-site predictor pretrained
independently of EnzymeForge on M-CSA~\cite{ribeiro2018mechanism} and UniProt
active-site labels, with a 30\% sequence-identity filter
(MMseqs2~\cite{steinegger2017mmseqs2}) against the test sets. It supplies a
catalytic probability, an MC-dropout uncertainty and a 128-d embedding per
residue; features are extracted offline and cached. The identity filter removes
detected homologs only, so remote homologs survive. The extraction pass is not
seeded, so re-running it does not reproduce the released cache bit-for-bit; the
cache is distributed with the data release. Its architecture and pre-training losses are shown in Fig.~\ref{fig:architecture}(c). In the scalar-only variant FA(sc), only the two scalar channels are used.

\textbf{Autoregressive (AR) head.} The optional AR head replaces the flat
classifier with a hierarchy-aware predictor with two parallel flows from
$\mathbf{z}$. A \emph{local} flow predicts the EC levels as a parent-conditioned
cascade, with children invalid under the EC tree masked, and supplies the
hierarchy-constrained prediction used for metrics. A \emph{global} flow predicts
the four levels independently and guards against cascade error propagation. The
losses are combined as $(1-w)\mathcal{L}_{\text{local}} + w\mathcal{L}_{\text{global}}$
with $w = 0.6$. This factorization permits meaningful coarse-level predictions
when the exact 4-digit EC number is unseen in training.

\subsection{Training and evaluation protocol}

\textbf{Training.} We use focal loss~\cite{lin2017focal} ($\gamma = 2$,
$\alpha = 0.25$) over the 5{,}106 long-tailed EC classes, with label smoothing
of $0.1$ on the flat classifier only, float32 throughout, and AdamW with a
cosine schedule (peak LR $1{\times}10^{-4}$; up to 30 epochs, 50 for
configurations carrying the AR head, with early stopping) on 1$\times$ NVIDIA
A100. Main-table results are averaged over seeds 42, 43 and 44; full
hyperparameters are in Supplementary Information, Section~\suppref{sec:supp_hparams}{S10}.

\textbf{Metrics.} We report accuracy, macro F1 and AUROC, and hierarchical
accuracy and macro F1 at each EC level (acc$_{\text{L1}}$--acc$_{\text{L4}}$,
f1$_{\text{L1}}$--f1$_{\text{L3}}$). On MechSplit only the hierarchical metrics are informative, for the reason given
above.

\textbf{Primary-EC scoring.} Enzymes may carry several EC numbers. The
class-overlap statistics quoted above are multi-label; counting only each
protein's primary EC gives 222 test classes of which 17 recur in training
(Supplementary Information, Section~\suppref{sec:supp_mechsplit}{S1}). The BLASTp and nearest-neighbor
baselines are scored with primary-EC scoring (Table~\ref{tab:mechsplit}).

\textbf{Intervals.} Test proteins sharing a target EC class share labels
and largely share errors, so protein-level tests overstate the effective sample
size. We resample target-EC classes (222 on MechSplit, 203 on the standard
split) with replacement 10{,}000 times, average seeds within each resample, and
take the standard deviation of the paired accuracy difference as the sampling
error $\mathrm{se}_c$. Training variance enters as
$\mathrm{se}_s=\sqrt{s_a^2/n_a+s_b^2/n_b}$, from the sample variance of each
arm's per-seed accuracies (three seeds, four for the sequence-only control and for CLEAN), and
the 95\% interval is $\Delta\pm1.96\sqrt{\mathrm{se}_c^2+\mathrm{se}_s^2}$
(Supplementary Information, Section~\suppref{sec:supp_significance}{S7}). A two-stage bootstrap that
also resamples seeds gives intervals of similar width. CLEAN's per-protein
predictions were recovered from its saved output and verified, for every run, to reproduce that run's
aggregate metrics before use. CLEAN was trained four times per split with the same script and settings (its default seed, 1234, and seeds 1, 2 and 3), so its own training variance enters $\mathrm{se}_s$ like any other arm's; none of
the intervals is corrected for multiplicity. Intervals whose bound is close to
zero should not be read as established.

\subsection{Reproducibility and configuration selection}

\textbf{Seeds.} The reported $\pm$ is a replicate standard deviation, not a
seed effect. The sweep driver derives the 90/10 train/validation partition from
the seed but did not seed PyTorch's global generators, so initialization,
dropout and batch order varied freely; re-training the MechSplit
\texttt{ar\_scalar\_forgeas} configuration at the same three seeds changed its
acc$_{\text{L1}}$ by $-$5.53, $-$3.84 and $+$4.25\,pp
(\path{reports/cofactor_delta_20260927/}), a run-to-run standard deviation of
3.70\,pp against 2.15\,pp across seeds. Reported values should be expected to
reproduce within the tabulated spreads, not exactly, and the spread is not a
reproducibility guarantee for any individual run. The driver now calls
\texttt{seed\_everything}; we report the numbers as measured rather than
retraining the sweep.

\textbf{Configuration selection.} The sweep evaluated 17 configurations on the
standard split and 19 on MechSplit, and the variants reported in
Tables~\ref{tab:standard} and~\ref{tab:mechsplit} are those that performed best
\emph{on the test set}; the best configuration differs between the benchmarks.
CLEAN was retrained four times per split with its published hyperparameters and had no
comparable freedom. Selecting a winner from 19 candidates on the same test set
that reports the margin biases it upward, and the bootstrap intervals do not
correct for selection. A selection-cost check on MechSplit (one of six configurations chosen on a random
2{,}000-protein subset, scored on the held-out 4{,}309, ten splits) is described in Supplementary Information, Section~\suppref{sec:supp_selection}{S11}.
\section{Results}

\subsection{Standard benchmarks overstate enzyme function prediction}
\label{sec:clean_collapse}

We first quantify the gap between perceived and actual model capability by
comparing CLEAN~\cite{yu2023enzyme} under
standard and entry-disjoint evaluation. On the standard split, where most
test EC classes also appear in training, our retrained CLEAN achieves acc$_{\text{L1}}$\,=\,0.951 (mean of four training runs; Table~\ref{tab:standard}), suggesting near-perfect
coarse-level prediction. CLEAN's own paper reports precision, recall, F1 and AUC
rather than per-level hierarchical accuracy, so there is no published L1 figure
to compare this against; 0.951 is our measurement of a CLEAN retrained on this
split's training partition.

\begin{figure}[!tbp]
  \centering
  \includegraphics[width=0.8\textwidth]{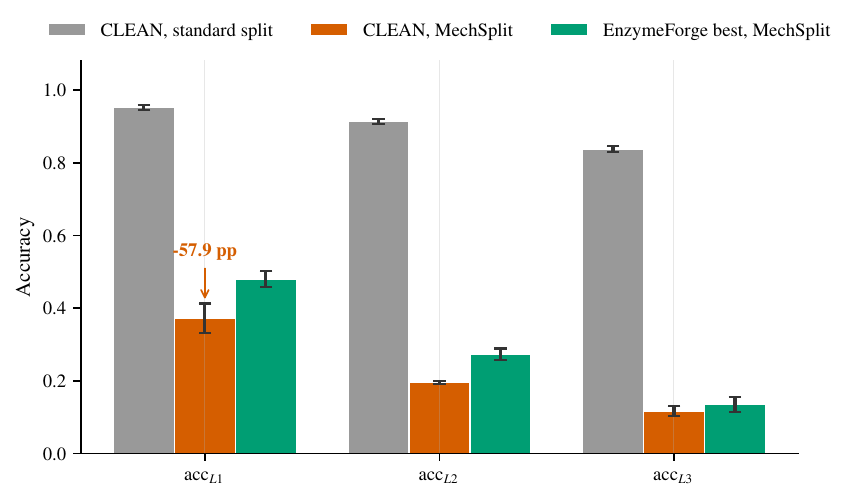}
  \caption{\textbf{CLEAN under standard and entry-disjoint evaluation.}
  Accuracy at EC levels 1--3 for CLEAN retrained on the standard split, CLEAN
  retrained on MechSplit, and the best EnzymeForge configuration on MechSplit
  (values in Tables~\ref{tab:standard} and~\ref{tab:mechsplit}).
  CLEAN bars are means of four training runs and EnzymeForge bars of three; error bars show the standard deviation over runs.}
  \label{fig:clean_collapse}
\end{figure}

MechSplit reduces this confound by assigning whole M-CSA entries to one
partition, so that most test EC classes are unseen in training (Methods;
Fig.~\ref{fig:clean_collapse}). When retrained under these
conditions, CLEAN's accuracy drops to 0.372 ($-$57.9\,pp; 0.324 to 0.411 across the four runs) and AUC falls to 0.504---indistinguishable from random. CLEAN's contrastive objective pulls
same-EC embeddings together, but when no anchor prototypes exist for test
classes, retrieval fails entirely. This limitation is not unique to CLEAN:
it applies to any method benchmarked exclusively on splits where train and
test share EC labels. We note that MechSplit removes train--test homology
along with mechanism overlap---10.0\% of its test proteins have a full-length
training homolog, against 83.2\% on the standard split---so this drop measures
out-of-distribution difficulty broadly rather than mechanism novelty in
isolation (Supplementary Information, Section~\suppref{sec:supp_seqid}{S5}).

\subsection{Model configurations}
\label{sec:approach}

EnzymeForge (hereafter \textbf{EF}; Methods, Fig.~\ref{fig:architecture}) is
evaluated as a baseline with three optional components. \textbf{EF} alone is the
baseline: sequence, structure and cofactor streams, concat fusion and a flat
5{,}106-class classifier. \textbf{+\,G} replaces concat with gated fusion,
\textbf{+\,FA} adds the ForgeAS stream (\textbf{FA(sc)}: its two scalar channels
only), and \textbf{+\,AR} replaces the flat classifier with the autoregressive
head.
Tables use additive notation, e.g., ``EF + G + AR + FA'' = all four
components enabled.
ForgeAS's standalone catalytic-residue accuracy and an analysis of what its
embedding encodes are reported in the technical report released with the code (\path{paper/technical_report.tex}).

\subsection{EnzymeForge against retrained CLEAN on the standard split and
MechSplit}
\label{sec:main_results}

We compare EF against CLEAN~\cite{yu2023enzyme}, retrained on each split's own
training partition. A second published method, GraphEC~\cite{song2024graphec},
is not compared: our reproduction fell far below its published performance for
reasons we could not identify, so it supports no comparative claim
(Supplementary Information, Section~\suppref{sec:supp_graphec}{S8}).

\textbf{What is and is not matched.} Both methods are evaluated on
identical test proteins and scored by one metric implementation, but the
training sets are not equal, and not in EF's favor. CLEAN is retrained on
every protein in the partition (74{,}487 on the standard split, 25{,}923 on
MechSplit) because its recipe uses no validation set, whereas EF holds out
10\% for early stopping and therefore trains on 66{,}735 and 23{,}331
respectively --- 10.4\% and 10.0\% less data than the baseline it is compared
against.

\paragraph{Standard split (541 test proteins, 5{,}106 EC classes).}
Table~\ref{tab:standard} compares all methods on the same 541 test
proteins. The full model (EF\,+\,G\,+\,AR\,+\,FA) reaches the highest accuracy
in the table
(0.511, $+$3.9\,pp over CLEAN's four-run mean) and the strongest hierarchy: the AR head lifts
acc$_{\text{L1}}$ to 0.965 and f1$_{\text{L1}}$ to 0.969, and combined with
ForgeAS yields the best acc$_{\text{L1}}$ (0.972) and f1$_{\text{L1}}$ (0.974),
$+$2.1 and $+$2.7\,pp over CLEAN.

\emph{None of these margins over CLEAN is resolved.} Under the intervals
described in Methods, no EF variant
differs from CLEAN with a 95\% interval that excludes zero at acc$_{\text{L1}}$
or acc$_{\text{L2}}$; the best, EF\,+\,G\,+\,AR\,+\,FA, differs by $+$2.08\,pp at acc$_{\text{L1}}$ ($-$0.50 to $+$4.65). At acc$_{\text{L3}}$ the flat baseline is $3.64$\,pp \emph{below} CLEAN ($-$8.47 to $+$1.20), and no variant is separable at any level
(Supplementary Information, Section~\suppref{sec:supp_significance}{S7}). A 2\,pp margin here is roughly eleven proteins, so this test set
cannot resolve differences of the size EF and CLEAN exhibit. The
defensible reading of Table~\ref{tab:standard} is that EF matches CLEAN on the
standard split; its point estimates are higher under distribution shift (Table~\ref{tab:mechsplit}), where the intervals below resolve some of the differences.

On macro F1 the two are likewise close: the best EF variant reaches 0.331
(EF\,+\,G\,+\,AR) against CLEAN's 0.312\,$\pm$\,0.016. The per-source breakdown (NEW-392
versus Price-149), which shows that the pooled margin averages two different
regimes, is in Supplementary Information, Section~\suppref{sec:supp_provenance}{S6}, and the AUROC discussion is in the technical report.
The entry-disjoint comparison below, where CLEAN and EF are
retrained on the same partition, is the more informative one.

\begin{table}[htbp]
  \caption{Standard split results}
  \label{tab:standard}
  \centering
  \setlength{\tabcolsep}{4pt}
  \begin{tabular}{lccccc}
    \toprule
    Model & Acc & mF1 & AUROC & acc$_{\text{L1}}$ & f1$_{\text{L1}}$ \\
    \midrule
    CLEAN  & .472$\pm$.018 & .312$\pm$.016 & ---   & .951$\pm$.008 & .947$\pm$.012 \\
    \midrule
    EF baseline        & .466$\pm$.012 & .297$\pm$.011 & .942$\pm$.006 & .930$\pm$.010 & .921$\pm$.020 \\
    EF + G + FA        & .503$\pm$.024 & .328$\pm$.014 & \textbf{.944}$\pm$.005 & .948$\pm$.019 & .927$\pm$.040 \\
    EF + G + AR        & .504$\pm$.015 & \textbf{.331}$\pm$.009 & .933$\pm$.002 & .965$\pm$.006 & .969$\pm$.012 \\
    EF + G + AR + FA   & \textbf{.511}$\pm$.015 & .329$\pm$.009 & .933$\pm$.006 & \textbf{.972}$\pm$.007 & \textbf{.974}$\pm$.011 \\
    \botrule
  \end{tabular}
  \footnotetext{(541 test proteins, 5{,}106
  EC classes). All methods are evaluated on the \emph{same} test set.
  G\,=\,gated fusion, FA\,=\,ForgeAS, AR\,=\,autoregressive head.
  EF variants are single models, mean$\pm$std over 3 seeds (42, 43, 44); CLEAN is mean$\pm$std over 4 runs (its default seed, 1234, and seeds 1, 2, 3). Best EF mean in bold (ties bolded jointly).
  All methods are scored with one metric implementation: macro F1
  averages over the classes present in $y_{\text{true}} \cup y_{\text{pred}}$
  (the \texttt{scikit-learn} default), and AUROC is macro one-vs-rest. CLEAN's
  AUROC is not shown: its inference returns a ranked shortlist of EC numbers per
  protein, not a score for every class, so the same estimator cannot be applied;
  the AUC its own pipeline reports uses a different estimator and is quoted in
  Section~\ref{sec:clean_collapse} only to compare CLEAN with itself across
  splits. CLEAN is
  run through its complete inference pipeline, with MaxSep and its GMM.}
\end{table}
\paragraph{MechSplit (6{,}309 test proteins, M-CSA-entry-disjoint split).}
EF with the AR head and ForgeAS scalar features achieves the best
acc$_{\text{L1}}$\,=\,0.481 and f1$_{\text{L1}}$\,=\,0.428 (the latter
tied with the AR head alone), exceeding the four-run mean of retrained CLEAN by about $+$10.8\,pp on both. The AR head alone is strongest at deeper
levels (acc$_{\text{L3}}$\,=\,0.140, f1$_{\text{L2}}$\,=\,0.116,
f1$_{\text{L3}}$\,=\,0.045).

Under the intervals described in Methods
(Supplementary Information, Section~\suppref{sec:supp_significance}{S7}), with CLEAN's four
runs contributing their own run-to-run term, EF\,+\,AR\,+\,FA(sc) exceeds CLEAN
by $+$10.84\,pp at acc$_{\text{L1}}$ (95\% CI 2.15 to 19.53) and by $+$7.74\,pp
at acc$_{\text{L2}}$ (1.84 to 13.64). Three further configurations with the AR
head are separable from CLEAN at acc$_{\text{L2}}$ only, each with a lower bound
under 1\,pp: EF\,+\,AR ($+$6.40, 0.94 to 11.86), EF\,+\,G\,+\,AR ($+$5.51, 0.45
to 10.58) and EF\,+\,G\,+\,AR\,+\,FA ($+$4.87, 0.37 to 9.37). No other
configuration is separable at acc$_{\text{L1}}$ (the next largest is EF\,+\,AR,
$+$8.05, $-$0.49 to 16.59), neither configuration without the AR head is
separable at any level, and none is separable at acc$_{\text{L3}}$ (largest:
EF\,+\,G\,+\,AR, $+$3.63, $-$0.62 to 7.88), a level where accuracy does not
exceed the trivial floor (below). A $t$-based interval with
Welch--Satterthwaite degrees of freedom excludes zero for the same five
comparisons. These five are not corrected for multiplicity, the configurations
were selected on the test set, and the acc$_{\text{L2}}$ margins are measured
against a baseline at the trivial floor (below), so we report them as
differences from CLEAN on this benchmark and not as established superiority.
Among component effects, the one resolved is the AR head over the flat
concatenation baseline: $+$6.65\,pp at acc$_{\text{L2}}$ (0.73 to 12.56), with
a lower bound under 1\,pp, while at acc$_{\text{L1}}$ ($+$5.77\,pp, $-$1.68 to
13.22) it is not resolved. Gating over the baseline ($+$3.86\,pp at L2, $-$1.95
to 9.68), the ForgeAS scalar features added to the AR head ($+$2.79\,pp at L1,
$-$2.68 to 8.26) and gating added to the AR head ($-$4.11\,pp at L1, $-$10.12
to 1.91) are not resolved. Test-set sampling alone would have resolved five further comparisons, among
them gating at L2, EF\,+\,AR against CLEAN at L1 and EF\,+\,G\,+\,AR against
CLEAN at L3; the training-variance term removes them.
Of the 66 comparisons, twelve exclude zero under sampling error alone and seven
once training variance is included.

\emph{Controls.} Two controls bound what the extra modalities add. A
sequence-only model, which keeps the frozen ESM-2 stream and the AR head and
drops structure, cofactor and ForgeAS (4 seeds), is not separable from
EF\,+\,AR (acc$_{\text{L1}}$ $-$2.95\,pp, $-$9.33 to $+$3.43) nor from
EF\,+\,G\,+\,AR\,+\,FA at any level. Its acc$_{\text{L2}}$ is $+$4.51\,pp above
the flat EF baseline ($-$0.44 to $+$9.46), unresolved but the size of the
AR-head effect, which is consistent with the AR head, not the added modalities,
accounting for that gain. The one gap is to EF\,+\,AR\,+\,FA(sc), at
acc$_{\text{L1}}$ ($-$5.74, $-$11.19 to $-$0.29), with an upper bound at zero;
at acc$_{\text{L2}}$ it is not resolved ($-$3.48, $-$7.53 to $+$0.58).
EF\,+\,G\,+\,AR\,+\,FA, which also uses ForgeAS, shows no such gap, so we
regard a ForgeAS contribution as unresolved. A 10-nearest-neighbor vote on
mean-pooled ESM-2 embeddings reaches acc$_{\text{L1}}$\,=\,0.350 and is not
separable from CLEAN there ($-$2.18\,pp, $-$11.65 to $+$7.30), though it is below
CLEAN at acc$_{\text{L2}}$ ($-$5.76, $-$9.90 to $-$1.62) and acc$_{\text{L3}}$
($-$3.48, $-$6.67 to $-$0.28); it is not separable from the flat EF
baseline ($-$4.46, $-$10.65 to $+$1.71), but it is below EF\,+\,AR ($-$10.23,
$-$18.27 to $-$1.10); BLASTp top-hit transfer, which finds any hit for only
1{,}142 of 6{,}309 proteins, reaches 0.097. The nearest-neighbor
intervals against EF configurations reflect test-set sampling only, since the EF
run-to-run term is not included for them; those against CLEAN include CLEAN's
run-to-run term (the vote itself is deterministic).

We compare every level against a constant predictor that
always emits the modal test class at that level
(\path{reports/trivial_floor/summary.json}): acc$_{\text{L1}}$\,=\,0.328,
acc$_{\text{L2}}$\,=\,0.205 and acc$_{\text{L3}}$\,=\,0.147. At L3 the margins
are small in absolute terms and the accuracy does not reach that floor:
f1$_{\text{L3}}$ exceeds CLEAN by only $0.2$\,pp against a seed spread of
$\pm$0.005, and acc$_{\text{L3}}$\,=\,0.140 against 0.147. At L1 and L2
EF\,+\,AR\,+\,FA(sc) clears the floor by $+$15.3 and $+$6.9\,pp, but retrained
CLEAN clears it by $+$4.4\,pp at L1 and falls $0.8$\,pp \emph{below} it at L2:
the acc$_{\text{L2}}$ margin is therefore measured against a baseline
performing at the trivial floor, and we report it as such. We therefore
report the point estimates and intervals above, and treat the L3 numbers as
indicative only.

\begin{table}[htbp]
  \caption{MechSplit results}
  \label{tab:mechsplit}
  \centering
  \setlength{\tabcolsep}{1.6pt}
  \begin{tabular}{lcccccc}
    \toprule
    Model & \rotatebox{70}{acc$_{\text{L1}}$} & \rotatebox{70}{acc$_{\text{L2}}$} & \rotatebox{70}{acc$_{\text{L3}}$} & \rotatebox{70}{f1$_{\text{L1}}$} & \rotatebox{70}{f1$_{\text{L2}}$} & \rotatebox{70}{f1$_{\text{L3}}$} \\
    \midrule
    Modal class        & .328 & .205 & .147 & --- & --- & --- \\
    \midrule
    CLEAN (4 runs)     & .372$\pm$.041 & .196$\pm$.004 & .116$\pm$.014 & .321$\pm$.034 & .088$\pm$.009 & .043$\pm$.006 \\
    \midrule
    EF baseline        & .395$\pm$.013 & .194$\pm$.024 & .121$\pm$.014 & .346$\pm$.011 & .079$\pm$.003 & .041$\pm$.001 \\
    EF + AR            & .453$\pm$.029 & .260$\pm$.019 & \textbf{.140}$\pm$.012 & \textbf{.428}$\pm$.015 & \textbf{.116}$\pm$.003 & \textbf{.045}$\pm$.005 \\
    EF + AR + FA(sc)   & \textbf{.481}$\pm$.021 & \textbf{.274}$\pm$.015 & .135$\pm$.021 & \textbf{.428}$\pm$.034 & .109$\pm$.014 & .042$\pm$.006 \\
    EF + G + FA        & .412$\pm$.019 & .229$\pm$.033 & .135$\pm$.029 & .375$\pm$.057 & .096$\pm$.021 & .044$\pm$.008 \\
    EF seq-only + AR (4 seeds) & .423$\pm$.021 & .239$\pm$.014 & .140$\pm$.019 & --- & --- & --- \\
    \midrule
    BLASTp top hit     & .097 & .062 & .036 & --- & --- & --- \\
    ESM-2 $k$-NN ($k$=10) & .350 & .139 & .082 & --- & --- & --- \\
    \botrule
  \end{tabular}
  \footnotetext{(6{,}309 test proteins,
  M-CSA-entry-disjoint split). Exact-match accuracy is ${\sim}$0 by construction and omitted.
  G\,=\,gated fusion, FA\,=\,ForgeAS, AR\,=\,autoregressive head,
  FA(sc)\,=\,scalar-only ForgeAS. EF variants are mean$\pm$std over 3
  seeds (42, 43, 44) except the sequence-only control (frozen ESM-2 stream and
  AR head only), which has 4 (42--45); CLEAN is mean$\pm$std over 4 runs (its default seed, 1234, and seeds 1, 2, 3). BLASTp top-hit
  transfer and a 10-nearest-neighbor vote on mean-pooled ESM-2 embeddings use
  the training partition only, with primary-EC scoring; F1 was not computed for
  these three rows. Best EF mean in bold (ties bolded jointly). Scoring as in
  Table~\ref{tab:standard}. The ``Modal class'' row is a constant predictor that
  always emits the most frequent test class at that level
  (\texttt{reports/trivial\_floor/summary.json}).}
\end{table}
\subsection{Component ablation}
\label{sec:ablation}

Table~\ref{tab:ablation} compares matched row pairs on MechSplit where exactly one factor
varies; all deltas are computed from 3-seed mean accuracies.

Ranked by their effect on MechSplit acc$_{\text{L1}}$, the four factors order
as follows: the autoregressive (AR) head first ($+$5.8\,pp), gated fusion
second ($+$4.2\,pp), the ForgeAS scalar channel on top of the AR head third
($+$2.8\,pp), and the full 130-d ForgeAS feature under gated fusion last and
negative ($-$2.5\,pp). Expressed against the pooled standard deviation
$\sqrt{(s_1^2 + s_2^2)/2}$ of the two rows differenced, those four deltas are 2.6, 1.5, 1.1 and
$-$0.9 pooled SD. Only the AR head clears two pooled SD, and only it does so
at L2 as well (3.1); the remaining three factors are ordered consistently
across seeds but individually within noise. The AR head's pair was not budget-matched in the original sweep: the AR rows
train under a 50-epoch ceiling and the flat baseline under 30--60
(Table~\ref{tab:ablation} caption). We therefore reran the concat baseline at
the AR rows' budget (50 epochs, patience 8; seeds 42--44), which early-stopped
at epochs 40, 27 and 23. It did not improve: acc$_{\text{L1}}$\,=\,0.382
against 0.395 in the original rows. Against this matched baseline the AR
head's margin is $+$7.1\,pp at 3.2 pooled SD on acc$_{\text{L1}}$ and
$+$8.8\,pp at 3.9 pooled SD on f1$_{\text{L1}}$, with the same sign in every
seed, so the $+$5.8\,pp in Table~\ref{tab:ablation} is conservative for the
concat pair rather than an upper bound. Read against the run-to-run scale
reported in Methods ($\sigma_{\text{run}}$\,=\,3.70\,pp, so a standard error of
3.02\,pp for a difference of two 3-run means), the matched margin is 2.3
standard errors and the unmatched $+$5.8\,pp is 1.9. That scale was measured on
one configuration (\texttt{ar\_scalar\_forgeas}) and is assumed here to apply to
the others.

These single-factor deltas do not add, and the failure is large enough to
qualify the ranking rather than decorate it. On MechSplit the concat
baseline reaches acc$_{\text{L1}}$\,=\,0.395; adding the AR head alone gives
0.453, adding gated fusion alone gives 0.437, and adding \emph{both} gives
0.412. An additive model predicts $+$9.9\,pp over the baseline against an
observed $+$1.7\,pp, an interaction of $-$8.3\,pp that exceeds either main
effect in magnitude (1.9 standard errors at the run-to-run scale above). The two factors the ranking places first and second are
therefore substitutes on this split rather than complements, which is why the
strongest MechSplit configuration pairs the AR head with \emph{concat}
fusion (EF\,+\,AR\,+\,FA(sc), 0.481) and not with gating
(EF\,+\,G\,+\,AR\,+\,FA, 0.432). The standard split behaves in the opposite
way: there the chain is monotone (0.930 baseline, 0.946 with gating, 0.965
adding the AR head, 0.972 adding ForgeAS), so gating and the AR head compose
in distribution and compete out of it.

The same budget-matched rerun exposes how little a single 3-seed row
establishes on a gated base. Rerunning \texttt{gated\_baseline} at 50/8 stopped
at epochs 24, 21 and 32; the original rows ran under a 30-epoch ceiling with
patience 5. Its acc$_{\text{L1}}$ is 0.394 against 0.437 in the original
rows ($-$4.3\,pp, $-$1.1 pooled SD). The change of budget and run-to-run noise
both enter this gap and we do not separate them: matched-seed retrains of one
configuration differ by several points in acc$_{\text{L1}}$ (Methods, ``Seeds''), so swings of this size occur without
any change to the model. Gated fusion's advantage over the concat
baseline on MechSplit is therefore $+$4.2\,pp (1.5 pooled SD) in the original
rows but $+$1.1\,pp (0.4 pooled SD) in the rerun pair, and $+$2.7\,pp (0.9
pooled SD) pooling both. The AR head on a gated base is $-$2.5\,pp
($-$0.9 pooled SD) against the original gated rows, $+$1.8\,pp (0.6 pooled SD)
against the rerun, and $-$0.3\,pp pooled, and its sign changes between seeds
($-$0.6, $+$8.4, $-$2.3\,pp against the rerun). We conclude that the AR head's
MechSplit benefit is established on the concat base and is not detectable on
the gated base, and that gated fusion's MechSplit benefit is a trend that did
not replicate cleanly. The original rows were produced without seeding PyTorch's
global generators (Methods, ``Seeds''), so a rerun differs from them by uncontrolled randomness as well as by
data partition and, here, by budget.

Carried to macro F1 the ordering is unchanged, but the AR head's margin widens to
$+$8.2\,pp at 6.1 pooled SD, the only component effect in this study that is
unambiguous on both metrics, while the ForgeAS scalar channel contributes
0.0\,pp. The defensible summary is that the AR head is the one component with a
reproducible effect, that it and gated fusion overlap rather than accumulate,
and that neither ForgeAS channel has yet earned a claim at this sample size.
On 5{,}796 same-EC pairs below 30\% identity, the
ForgeAS active-site embedding separates shared catalysis from background only
weakly (AUROC 0.724) and is not reliable as a retrieval criterion (technical report).
Relative to the no-ForgeAS baseline gated fusion adds $+$4.2\,pp
acc$_{\text{L1}}$ and $+$3.9\,pp acc$_{\text{L2}}$ on MechSplit and $+$3.5\,pp
accuracy, $+$3.0\,pp acc$_{\text{L2}}$ on the standard split (3-seed means over
seeds 42--44). These margins are between 1.35 and 1.66 pooled standard
deviations, so we read them as consistent trends rather than established
effects; per-run values are in \path{reports/ground_truth/} and the
margin-to-noise ratios in \path{reports/pooled_sd_margins/}.
The cofactor stream is tested separately (Section~\ref{sec:cofactor_ablation}).

\begin{table}[htbp]
  \caption{Component isolation on MechSplit}
  \label{tab:ablation}
  \centering
  \begin{tabular}{llrrr}
    \toprule
    Comparison & Factor & $\Delta$L1 & $\Delta$L2 & $\Delta$L3 \\
    \midrule
    + AR vs.\ base         & AR head       & $+$5.8  & $+$6.6  & $+$1.8 \\
    + AR+FA vs.\ +AR       & ForgeAS(sc)   & $+$2.8  & $+$1.3  & $-$0.5 \\
    + G+FA vs.\ +G         & ForgeAS(full) & $-$2.5  & $-$0.3  & $+$1.0 \\
    + G vs.\ base          & Gated fusion  & $+$4.2  & $+$3.9  & $+$0.4 \\
    \botrule
  \end{tabular}
  \footnotetext{Each row pair
  varies one architectural factor; $\Delta$ is the change in hierarchical
  accuracy (pp) between 3-seed (42, 43, 44) mean accuracies. The
  $+$AR-versus-baseline pair is \emph{not} matched on training budget in these
  rows (AR rows: up to 50 epochs, patience 8; baseline: a 60-epoch ceiling at
  seed~42 and 30 at seeds~43 and~44); a rerun of the baseline at 50/8 gives a
  larger margin, $+$7.1\,pp at L1, and on a gated base the AR head is not
  detectable (main text). Of the other three pairs, two are budget-matched and
  $+$G-versus-baseline is not matched at seed~42 (Supplementary Information, Section~\suppref{sec:supp_convergence}{S4}).}
\end{table}

\subsection{Pre-registered cofactor ablation}
\label{sec:cofactor_ablation}

The cofactor stream is enabled in every configuration of
Tables~\ref{tab:standard}--\ref{tab:ablation}, so none of those deltas
attributes anything to it. We therefore ran a pre-registered ablation on
MechSplit, with the protocol fixed before any run
(\path{scripts/cofstudy/PROTOCOL.md}): the full model (\emph{on}) against three
capacity-matched controls---descriptor zeroed (\emph{zero}), descriptor permuted
across proteins (\emph{shuffle}) and branch removed (\emph{off})---and a
leakage-controlled arm (\emph{noleak}), at ten shared seeds each, 50 runs from a
single commit. Against the capacity-matched \emph{zero} control the cofactor
input moves acc$_{\text{L1}}$ by $+$2.28\,pp (paired 95\% CI $-$0.37 to
$+$4.94; cluster$\times$seed CI $-$1.27 to $+$6.26; 7/10 seeds), which fails the
pre-registered criterion that both lower bounds exceed zero. The contribution is
therefore \emph{not demonstrated}. The data bound it at $+$4.9\,pp, and with the
observed paired standard deviation (3.71\,pp) the design detected 3.70\,pp at
80\% power, so smaller effects remain possible; the reduction in paired spread
that shared seeding was expected to deliver did not occur. Levels 2 and 3 are
tight nulls ($+$0.24 and $-$0.00\,pp). Among the secondary contrasts
(Holm-adjusted within family), permuting the descriptors across proteins
reproduces most of the difference (\emph{shuffle} $-$ \emph{zero}
$+$2.06\,pp, 9/10 seeds, Holm $p = 0.067$) while \emph{on} $-$ \emph{shuffle} is
$+$0.22\,pp (5/10 seeds), and the branch's parameters alone contribute nothing
(\emph{zero} $-$ \emph{off} $+$0.64\,pp); no secondary contrast meets the
adjusted threshold. The pattern is consistent with a non-specific input effect
rather than with protein-specific cofactor identity, but under the protocol this
reading is descriptive and we do not claim it as a result. The stratified
comparison no longer argues against a cofactor effect as it did at three seeds:
the gain is $+$2.36\,pp on the 5{,}829 descriptor-bearing test proteins against
$+$1.35\,pp on the 480 without, though with 480 proteins and paired spreads of
2--4\,pp the difference is untested. The earlier three-seed pair
(\path{reports/cofactor_delta.csv}) is reported as history and is not pooled with
these runs. All contrasts, at every EC level, are in
Supplementary Information, Table~\suppref{tab:cofactor-contrasts}{S3}; per-run outputs are in
\path{reports/cofactor_study/}.

\subsection{Template information in the cofactor input}
\label{sec:cofactor_leakage}

The cofactor descriptor is
computed from ligands that AlphaFill transplants out of PDB structures it
selects by similarity to the query, a set of homologs that the MechSplit
training-list filter does not touch. Of the 6{,}309 test proteins, 6{,}122 have
an AlphaFill record, 5{,}834 have at least one transplant source and 5{,}795
(91.9\%) have a source with a known EC number
(\path{reports/jbhi_revision/alphafill_leakage_mechsplit_full_summary.txt}).
For 95.3\% of those 5{,}795 at least one source shares the protein's full
four-digit EC, against 2.1\% when sources are shuffled across proteins (98.8,
97.8 and 97.4\% at the first three levels, against 33.8, 14.2 and 6.2\%). Label
information is therefore present in the sources, and the trained model uses the
input: on the three published ForgeAS-scalar checkpoints, zeroing the cofactor
matrices at test time lowers first-level accuracy by 2.58\,pp (95\% interval
$-$4.14 to $-$1.05), and shuffling them across proteins by 2.00 to 2.39\,pp, in
all three seeds (\path{reports/jbhi_revision/cofactor_testtime_delta_ci.csv};
intervals reflect test-set sampling only). This shows reliance, not benefit. The retrained controls
that separate the two are those of Section~\ref{sec:cofactor_ablation}. Rebuilding the
descriptor with the original extraction code while excluding every ligand
transplanted from a PDB entry annotated with any of the 293 EC numbers present in
the MechSplit test set---which removes 105{,}507 of 555{,}047 transplant hits
(19\%) and leaves 2{,}912 of 29{,}919 descriptor-bearing proteins without a
descriptor---gives an arm that differs from the unmodified model by
$+$0.72\,pp at acc$_{\text{L1}}$ (95\% CI $-$0.94 to $+$2.38). Transplant
provenance therefore does not account for the stream's behavior. The rebuilt
descriptors reproduce the shipped file for 499 of 500 sampled proteins, and
differences attributable to AlphaFill server updates since the original build
affect 22 of 32{,}232 proteins. The 8.1\% of proteins without an EC-annotated
source remain uncovered.
\section{Discussion}

Conventional EC benchmarks overstate predictive capability when train and test
share labels and homologous sequences: on MechSplit, our entry-disjoint split, a
retrained CLEAN loses more than half of its first-level accuracy
(Section~\ref{sec:clean_collapse}). That drop is not a clean measure of mechanism
novelty, because MechSplit also has far less train--test homology
(Limitations). EnzymeForge's best MechSplit configuration exceeds the four-run mean
of retrained CLEAN at the first level ($+$10.84\,pp, 2.15 to 19.53), and four
configurations with the autoregressive head exceed it at the second; on the
standard split EF matches CLEAN. We do not read this as established superiority:
the intervals are not corrected for 66 comparisons, the configurations were
selected on the test set, the second-level lower bounds are under 2\,pp, and at
that level CLEAN performs at the trivial floor.

Component isolation (Table~\ref{tab:ablation}) attributes the MechSplit gain to
the autoregressive EC head on the concat base; on a gated base its effect is not
detectable (Section~\ref{sec:ablation}). The component ordering on MechSplit
acc$_{\text{L1}}$ is: AR head, gated fusion, ForgeAS scalar channel, full ForgeAS
embedding, and only the first clears two pooled standard deviations of seed
noise. Gated fusion's margins are trends that did not replicate cleanly, and
ForgeAS is unresolved: its scalar channel is an accuracy effect that does not
survive class balancing, and the full embedding is slightly negative under gated
fusion. We therefore present the ordering, not the individual magnitudes, as the
result.

Reports of EC prediction accuracy should supplement sequence-identity splits with
entry-disjoint evaluation, especially where targets are distant from training
data. Cofactor information is available at scale through
AlphaFill~\cite{hekkelman2023alphafill} and experimental
databases~\cite{fischer2010ebi}; whether it helps is tested in
Section~\ref{sec:cofactor_ablation}. We report
raw model predictions throughout, without label diffusion, to isolate
architectural contributions.

\subsection{Limitations}
\label{sec:limitations}

\emph{Statistics.} The training-variance term of the intervals rests on three
seeds per EF configuration (four for the sequence-only control), which gives two
degrees of freedom, and on four runs of CLEAN, which gives three. A $t$-based
interval that accounts for this keeps the five resolved comparisons with CLEAN
(Results). No correction is applied across
comparisons. We therefore treat intervals whose bound is close to zero as not
established.

\emph{Selection on the test set.} The variants reported in
Tables~\ref{tab:standard} and~\ref{tab:mechsplit} were chosen from the 17
(standard split) and 19 (MechSplit) configurations of the sweep by their
test-set performance, and the best configuration differs between the
two benchmarks (Methods). This biases the reported margins upward; the bootstrap intervals
do not correct for it. A selection-cost check on MechSplit (Methods) put the cost at about 0.1\,pp, which bounds but does not
remove the concern, and covers only six configurations (Supplementary Information, Section~\suppref{sec:supp_selection}{S11}).

\emph{Split construction.} MechSplit is released as a fixed artifact that can be
audited and reused, not as a procedure that can be rerun (Methods).
Entries are linked to proteins by EC number alone, M-CSA covers
1{,}003 entries across 874~EC classes, and generalization to the full EC tree
($>$8{,}000 classes) is untested.

\emph{What the CLEAN drop measures.} The two training lists are not matched
(Methods, ``Training-set asymmetry''), which makes MechSplit harder, so the CLEAN drop mixes
mechanism novelty, homology removal and training-set construction.
Re-weighting MechSplit's test proteins to the standard split's best-hit identity
mix narrows the acc$_{\text{L1}}$ gap from 50.5 to 27.5\,pp for the AR baseline
and from 57.9 to 32.9\,pp for CLEAN (mean of four runs), so homology explains part of the drop; the
re-weighting does not control training-set size or EC overlap, and rests on
84 proteins at 40\% identity or above (technical report). A further
confound: the multimodal baseline without the AR head (0.395) is not separable
from retrained CLEAN (0.372; $+$2.28\,pp, $-$5.94 to $+$10.50), so the resolved
margins appear only with the hierarchical decoder, and because most test EC classes are unseen
in training, a hierarchical decoder can emit a coarse level where CLEAN's MaxSep
retrieval is confined to training classes. Part of the margin therefore measures
output parameterization rather than input modalities.

\emph{Input provenance.} Only 51.8\% of the 541 standard-split test
proteins carry a cofactor descriptor, and all 149 Price proteins carry none and
are evaluated on ESMFold rather than AlphaFold structures, so the standard-split
results mix two input regimes (Supplementary Information, Sections~\suppref{sec:supp_alphafill}{S2} and~\suppref{sec:supp_provenance}{S6}).

\emph{Cofactor stream.} The pre-registered ablation did not demonstrate a
contribution from the cofactor stream, and effects smaller than its design could
detect remain possible (Section~\ref{sec:cofactor_ablation}); test proteins without an EC-annotated
transplant source remain uncovered by the leakage analysis
(Section~\ref{sec:cofactor_leakage}).

\emph{Scope.} Evaluation is single-label (about 3\% of SwissProt enzymes
carry multiple EC annotations).

\subsection{Future directions}
\label{sec:future}

Several extensions follow from these results. Entry-disjoint evaluation could be
extended to other function-prediction tasks. Within enzyme function, linking
M-CSA entries to proteins through curated catalytic residues or mechanism
annotations, rather than through EC numbers, would let a benchmark of this kind
test mechanistic similarity directly, and widening coverage beyond the entries
M-CSA curates would show whether the pattern holds across the EC tree. A split
matched on train--test homology would separate the contribution of entry novelty
from that of homology removal, which the re-weighting above only approximates.
Training the ForgeAS embedding with a loss that explicitly separates
catalytic classes is the natural next test of whether active-site features help
(cf.\ EasIFA~\cite{wang2024easifa}, EnzymeCAGE~\cite{wang2026enzymecage}; DRFP
reaction descriptors~\cite{probst2022reaction} are another option). Resolving a
cofactor effect smaller than the present design could detect would need a larger
study, and multi-label scoring would extend the evaluation to enzymes with more
than one EC annotation.
\section{Conclusions}

We built MechSplit, an entry-disjoint benchmark of 34{,}644 enzymes from
1{,}003 M-CSA entries, and released it as a fixed artifact that can be audited
and reused. Two findings hold under it. First, standard splits overstate what EC
predictors achieve on enzymes unlike their training data: a retrained CLEAN
falls from 0.951 first-level accuracy on the standard split to 0.372 on MechSplit (means of four runs), a drop that mixes entry novelty with homology removal and
training-set construction. Second, of the components we tested, only the
autoregressive hierarchical output head gives a resolved gain ($+$6.65\,pp at
the second EC level). Configurations with that head exceed CLEAN on MechSplit, one at
the first level ($+$10.84\,pp, 2.15 to 19.53) and four at the second, in
intervals that are not corrected for multiplicity or for selection on the test
set; on the standard split none differs from CLEAN. We find no resolved benefit from structure or
cofactor inputs, and an active-site contribution remains unresolved. For
practice, reports of EC prediction accuracy should supplement sequence-identity
splits with entry-disjoint evaluation, and a hierarchical output head is the
design choice our analysis supports. Comparisons should also carry intervals
that include run-to-run training variance for every method compared: across
four training runs, CLEAN's first-level accuracy on MechSplit ranged over
8.7\,pp, and adding its three further runs changed which comparisons exclude zero; without the training-variance term, twelve rather than seven of our 66 comparisons would have done so.

\backmatter

\bmhead{Supplementary information}
\textbf{Supplementary Information} is included in this document as an appendix,
after the references.
Sections S1--S11: MechSplit construction; AlphaFill cofactor coverage; the
cofactor descriptor; training convergence; train--test homology in each split;
heterogeneity of the standard test set; paired intervals against CLEAN; the
GraphEC exclusion note; the cofactor ablation; training hyperparameters; and
the cost of selecting configurations on the test set.

\section*{List of abbreviations}
\begin{description}
\item[acc$_{\text{L}k}$, f1$_{\text{L}k}$] accuracy and macro F1 at EC level $k$
\item[AR] autoregressive (output head)
\item[AUC, AUROC] area under the receiver operating characteristic curve
\item[CI] confidence interval
\item[EC] Enzyme Commission
\item[EF] EnzymeForge
\item[ESM] Evolutionary Scale Modeling (protein language model)
\item[FA, FA(sc)] ForgeAS active-site features; scalar-only variant
\item[FFN] feed-forward network
\item[G] gated fusion
\item[GMM] Gaussian mixture model
\item[GNN] graph neural network
\item[$k$-NN] $k$-nearest neighbors
\item[LN] layer normalization
\item[LR] learning rate
\item[MC] Monte Carlo
\item[M-CSA] Mechanism and Catalytic Site Atlas
\item[mF1] macro F1
\item[MLP] multilayer perceptron
\item[PDB] Protein Data Bank
\item[PLP] pyridoxal 5$'$-phosphate
\item[pp] percentage points
\item[SD] standard deviation
\end{description}

\section*{Declarations}

\bmhead{Ethics approval and consent to participate}
Not applicable.

\bmhead{Consent for publication}
Not applicable.

\bmhead{Availability of data and materials}
Source code, the MechSplit split artifact, and the analysis and evaluation
scripts that reproduce every table in this paper are available at
\url{https://github.com/HySonLab/EnzymeML}
under the MIT License. The state of the repository described here is tagged
\texttt{v1.0-bmc}.
Trained model checkpoints and the precomputed per-protein features are too
large to distribute with the source and are deposited separately at Zenodo
(\url{https://doi.org/10.5281/zenodo.22809900});
\path{scripts/download_data.sh} retrieves them and verifies each archive
against its published SHA-256 checksum before extracting. The deposit
contains what is needed to reproduce the reported evaluation: the processed
dataset files, ESM-2 and ForgeAS tensors for the 6{,}799 held-out test
proteins (541 standard-split and 6{,}309 MechSplit test proteins, 51 in both), every trained checkpoint including the two leakage controls, and
the GraphEC auxiliary inputs. Training-set feature caches are not deposited;
they are regenerated from the deposited ForgeAS checkpoint with the shipped
extraction script, subject to the unseeded-extraction caveat noted in
Methods.
Raw data sources include M-CSA (accessed 2026-04-02; \url{https://www.ebi.ac.uk/thornton-srv/m-csa/}),
UniProt (\url{https://www.uniprot.org/}), AlphaFill
(\url{https://alphafill.eu/}), and AlphaFold DB
(\url{https://alphafold.ebi.ac.uk/}).
The MechSplit partition is distributed as a data artifact rather than a build
recipe: the script that generated it was not preserved, so it cannot be rebuilt
from source. \path{scripts/validate_mechsplit_artifact.py} re-derives the
partition sizes, the M-CSA entry bookkeeping, the absence of accession overlap
and the EC-overlap statistics directly from the shipped file
(Supplementary Information, Section~\suppref{sec:supp_mechsplit}{S1}).

\bmhead{Competing interests}
The authors declare that they have no competing interests.

\bmhead{Funding}
This research received no specific grant from any funding agency in the
public, commercial, or not-for-profit sectors.

\bmhead{Authors' contributions}
T.S.H.\ conceived the project. H.L.H.N.\ and T.S.H.\ developed the methodology. H.L.H.N.\ designed the MechSplit benchmark,
implemented the EnzymeForge architecture and ForgeAS active-site
predictor, conducted all experiments and analyses, and wrote the original
manuscript. H.N.V.\ and T.S.H.\ supervised the research, provided
guidance on experimental design, and revised the manuscript.

\bmhead{Acknowledgements}
We thank the developers of CLEAN, GraphEC, and Squidly for making their
code publicly available. Computational resources were provided by the
HySonLab cluster.

\bmhead{Use of AI-assisted tools}
Claude Code (version 2.1.0) and Claude (both Anthropic), running the Claude
Fable 5.2 and Claude Opus 5.5 models, were used to assist with
writing, running and reviewing analysis code, with checking reported values
against result files, and with drafting and revising parts of the manuscript
text, under the authors' direction. No data or results were generated by these
tools. The authors reviewed and verified all output and take full
responsibility for the content.


\clearpage
\section*{Supplementary Information}
\setcounter{section}{0}
\setcounter{table}{0}
\renewcommand{\thesection}{S\arabic{section}}
\renewcommand{\thetable}{S\arabic{table}}
\renewcommand{\theHsection}{S\arabic{section}}
\renewcommand{\theHtable}{S\arabic{table}}
\renewcommand{\topfraction}{0.95}
\renewcommand{\bottomfraction}{0.95}
\renewcommand{\textfraction}{0.05}
\renewcommand{\floatpagefraction}{0.8}
\noindent Notation follows the main text: acc$_{\text{L}k}$ is accuracy at EC level $k$ and pp denotes percentage points. The full previous supplement (ablation sweep, design rationale, ForgeAS analyses, per-class tables and extended methods) is in the repository (\url{https://github.com/HySonLab/EnzymeML}) as \path{paper/technical_report.tex}.

\section{MechSplit construction}
\label{sec:supp_mechsplit}
MechSplit is built from the 1{,}003 M-CSA entries~\cite{ribeiro2018mechanism} in \path{data/processed/mechsplit/mcsa_entries.json}, which carry 874 distinct EC numbers, expanded to 34{,}644 protein sequences by mapping to the CLEAN training set via EC number. Each M-CSA entry is assigned in its entirety to one side of the split, so no two proteins sharing an entry fall on opposite sides. The shipped artifact records 1{,}002 partitioned entries, 802 train and 200 test, which expand to 28{,}335 training and 6{,}309 test proteins. No mechanism-\emph{similarity} clustering is performed: two entries with comparable chemistry can fall on opposite sides. The grouping is also largely collinear with EC: 89 of the 874 ECs carry more than one entry (218 of the 1{,}003 entries), so 785 entries (78.3\%) are the sole entry for their EC. MechSplit is therefore an M-CSA-entry-disjoint and largely EC-disjoint partition, not a partition by mechanistic similarity.

\emph{Provenance of the partition.} The script that produced the split was not preserved. A later clustering script, now tracked as \path{enzymeforge/data/mechsplit.py}, postdates the artifact by a week, and at its default threshold it groups the 1{,}003 entries into 502 clusters rather than the artifact's 1{,}002 single-entry groups, so it is not the builder of record. The artifact stores no entry identifiers, so the one entry absent from it cannot be named. We distribute the split as a data artifact (\path{data/enzymeforge/processed/mechsplit.pkl}), which is the object of record for every MechSplit number. \path{scripts/validate_mechsplit_artifact.py} re-derives the partition sizes, entry bookkeeping, absence of accession overlap and EC-overlap statistics from the shipped file. Of the 28{,}335 training proteins, 25{,}923 are retained by a 30\%-identity filter, then split 90/10 into 23{,}331 training and 2{,}592 validation proteins. All 6{,}309 test proteins are evaluated. Counted multi-label, they span 293 EC classes, of which 256 are entirely disjoint from training; counting only each protein's primary EC gives 222 classes, 17 of which recur in training.

\section{AlphaFill cofactor coverage}
\label{sec:supp_alphafill}
AlphaFill~\cite{hekkelman2023alphafill} supplies a non-zero cofactor descriptor for 91.5\% of the full dataset, 92.9\% of the MechSplit training split, 91.4\% of the standard training split and 92.4\% of the MechSplit test split, but only 51.8\% of the 541-protein standard test set: all 149 Price proteins carry an identically-zero descriptor, as do 112 of the 392 NEW-392 proteins. Proteins without cofactors carry a zero descriptor, so the branch emits a constant.

\section{Cofactor descriptor}
\label{sec:supp_cofactor_desc}
The descriptor is computed per residue and is 21-dimensional: one proximity value followed by a 20-way one-hot type indicator (\path{enzymeforge/data/cofactor_extractor.py}). For each residue we take the distance from its C$\alpha$ atom to the nearest heteroatom of any ligand transplanted by AlphaFill, divide by a 20~\AA{} cutoff and clip to $[0,1]$. The one-hot block encodes the type of that nearest ligand over HEM, FAD, FMN, NAD, NAP, PLP, TPP, COA, SAM, ATP, MG, ZN, FE, FE2, MN, CU, CA, MO, NI and CO. Residues whose nearest ligand is outside this set keep a zero type block and their distance value. There is no pooling over cofactors and no multi-hot encoding.

\section{Training convergence}
\label{sec:supp_convergence}
The 22 AR runs whose configuration is preserved (of 24 in total) train for up to 50 epochs (early stopping, patience 8). Of the 18 non-AR runs, 11 were configured at 30 epochs (patience 5), six at 50 and one at 60, so the non-AR standard-split rows in main-text Table~1 average across two budgets. On MechSplit the AR rows ran 50, 38 and 37 epochs across seeds 42--44, whereas the concat baseline stopped at 35, 24 and 22, so the AR contribution confounds the head with the schedule. We reran the concat baseline at the AR budget (50 epochs, patience 8, seeds 42--44): the reruns early-stopped at epochs 40, 27 and 23 with acc$_{\text{L1}}$ of 0.395, 0.369 and 0.382, no better than the original baseline (0.384, 0.392, 0.409), so the extra budget was not the source of the AR margin. The pair $+$G versus baseline is not budget-matched at seed 42. Seed 44 of the concat rerun and of the gated rerun were resumed from checkpoints; the checkpoint stores no random-generator state, so a resumed run does not replay the original stochastic path.

\section{Train--test homology in each split}
\label{sec:supp_seqid}
We searched every test protein against its own split's training set with MMseqs2~\cite{steinegger2017mmseqs2} (release 18.8cc5c, sensitivity 7.5, $E \le 10^{-3}$, self-hits excluded). The full-length regime requires the alignment to cover at least 80\% of both sequences; the local regime accepts any coverage. Table~\ref{tab:supp_homology} gives the results.
\begin{table}[!ht]
\centering\footnotesize
\caption{Availability of training homologs per split}
\label{tab:supp_homology}
\setlength{\tabcolsep}{3pt}
\begin{tabular}{llcccc}
\toprule
Regime & Split & has hit & median id & $\geq$30\% id & $\geq$50\% id \\
\midrule
\multirow{2}{*}{full-length} & standard  & 83.2\% & 55.0\% & 77.3\% & 49.0\% \\
                             & MechSplit & 10.0\% & 32.3\% &  6.6\% &  0.4\% \\
\midrule
\multirow{2}{*}{local}       & standard  & 97.0\% & 51.6\% & 91.9\% & 51.8\% \\
                             & MechSplit & 25.6\% & 32.6\% & 17.6\% &  1.6\% \\
\bottomrule
\end{tabular}
\tabnote{Fractions are over all test proteins; median identity is over those with a hit.}
\end{table}
MechSplit strips train--test homology as well as mechanism overlap. CLEAN's 57.9\,pp drop in acc$_{\text{L1}}$ (four-run means) from the standard split to MechSplit is therefore confounded across mechanism novelty, near-absence of homologous training sequences and a smaller training set (25{,}923 proteins after the 30\%-identity filter, versus 74{,}487). We treat MechSplit as a hard out-of-distribution benchmark, not as an isolated test of mechanism generalization. A homology-matched control split at fixed training-set size would be needed to separate the factors.

\section{The standard test set is not homogeneous}
\label{sec:supp_provenance}
The 541-protein standard test set joins two sources that differ in the inputs EnzymeForge consumes. Of the 392 NEW-392 proteins~\cite{yu2023enzyme}, 382 carry AlphaFold~\cite{jumper2021alphafold} models, five ESMFold predictions and five structures of unrecorded source, and 280 a non-zero cofactor descriptor. All 149 Price proteins~\cite{price2018uc} are ESMFold~\cite{lin2023evolutionary} predictions with an identically-zero cofactor block. On NEW-392 the full model leads CLEAN~\cite{yu2023enzyme} on all four metrics; on Price-149 it trails CLEAN on both flat metrics ($-$2.7\,pp accuracy, $-$1.1\,pp macro F1) while keeping a hierarchical lead. The pooled parity with CLEAN is therefore an average of a gain and a loss. Price-149 is also a different, harder data source: CLEAN alone drops 13.0\,pp in accuracy between the subsets. Every EnzymeForge variant loses between 1.51 and 2.03 times CLEAN's drop. The present test sets cannot separate degraded inputs from task difficulty. The per-subset table is in the technical report.

\section{Paired intervals against CLEAN}
\label{sec:supp_significance}
Test proteins that share a target EC class share labels and largely share errors, so protein-level tests overstate the effective sample size. We resample whole target-EC classes (222 on MechSplit, 203 on the standard split) with replacement, 10{,}000 times, averaging seeds within each resample, and add training variance as $\mathrm{se}_s=\sqrt{s_a^2/n_a+s_b^2/n_b}$ from per-seed accuracies; the interval is $\Delta\pm1.96\sqrt{\mathrm{se}_c^2+\mathrm{se}_s^2}$. Table~\ref{tab:supp_cluster} gives the MechSplit contrasts. Of 66 comparisons (51, plus 15 for the sequence-only control), twelve exclude zero under sampling error alone and seven with training variance; a two-stage bootstrap that also resamples seeds keeps five. CLEAN enters as four runs per split (its default seed, 1234, and seeds 1, 2 and 3), so its own training variance is represented. Two limitations apply: each seed variance rests on three runs (four for the sequence-only control and for CLEAN); and the configurations were selected on the test set, with no correction for multiplicity. On MechSplit, EF\,+\,AR\,+\,FA(sc) is separable from CLEAN at acc$_{\text{L1}}$ and four configurations with the AR head at acc$_{\text{L2}}$; a $t$-based interval with Welch--Satterthwaite degrees of freedom excludes zero for the same five. On the standard split no configuration is separable from CLEAN. The intervals are in \path{reports/jbhi_revision/combined_interval_results.csv}; those against CLEAN as four runs supersede the corresponding rows there and are in \path{reports/clean_baseline/retrains/combined_interval_clean4_mechsplit.csv} and \path{reports/clean_baseline/retrains/combined_interval_clean4_standard.csv}.

\section{GraphEC exclusion note}
\label{sec:supp_graphec}
GraphEC~\cite{song2024graphec} is not part of the main-text comparisons. Our reproduction on the 541-protein standard test set, using the released checkpoints through the complete pipeline with label diffusion at $\lambda = 1$, reached an accuracy of 0.366, far below the published numbers, and we could not identify the cause; we base no claim on it. GraphEC was also never usable on MechSplit: the pretrained release is fit on the full CLEAN label space of 5{,}106 EC classes, which contains every MechSplit test class, and a retrained alternative had structural features for only 2.3\% of the data (795 of 34{,}644 proteins).

\begin{table}[!ht]
\centering\footnotesize
\caption{Paired differences in percentage points, with 95\% intervals}
\label{tab:supp_cluster}
\begin{tabular}{lccc}
\toprule
Comparison & acc$_{\text{L1}}$ & acc$_{\text{L2}}$ & acc$_{\text{L3}}$ \\
\midrule
\multicolumn{4}{l}{\emph{MechSplit, EF minus CLEAN}} \\
EF base & $+$2.28 [$-$5.94, $+$10.50] & $-$0.25 [$-$5.20, $+$4.70] & $+$0.49 [$-$2.99, $+$3.97] \\
EF\,+\,G & $+$6.45 [$-$2.57, $+$15.46] & $+$3.61 [$-$1.74, $+$8.96] & $+$0.88 [$-$3.53, $+$5.28] \\
EF\,+\,AR & $+$8.05 [$-$0.49, $+$16.59] & \textbf{$+$6.40 [$+$0.94, $+$11.86]} & $+$2.33 [$-$1.70, $+$6.35] \\
EF\,+\,AR\,+\,FA(sc) & \textbf{$+$10.84 [$+$2.15, $+$19.53]} & \textbf{$+$7.74 [$+$1.84, $+$13.64]} & $+$1.86 [$-$2.46, $+$6.19] \\
EF\,+\,G\,+\,FA & $+$3.95 [$-$2.97, $+$10.88] & $+$3.27 [$-$2.35, $+$8.90] & $+$1.90 [$-$2.90, $+$6.71] \\
EF\,+\,G\,+\,AR & $+$3.95 [$-$3.93, $+$11.83] & \textbf{$+$5.51 [$+$0.45, $+$10.58]} & $+$3.63 [$-$0.62, $+$7.88] \\
EF\,+\,G\,+\,AR\,+\,FA & $+$5.99 [$-$1.53, $+$13.52] & \textbf{$+$4.87 [$+$0.37, $+$9.37]} & $+$3.26 [$-$1.37, $+$7.89] \\
\midrule
\multicolumn{4}{l}{\emph{MechSplit, component contrasts}} \\
AR head (AR $-$ base) & $+$5.77 [$-$1.68, $+$13.22] & \textbf{$+$6.65 [$+$0.73, $+$12.56]} & $+$1.83 [$-$1.58, $+$5.24] \\
Gating (G $-$ base) & $+$4.16 [$-$2.53, $+$10.86] & $+$3.86 [$-$1.95, $+$9.68] & $+$0.39 [$-$3.47, $+$4.24] \\
FA scalar on AR & $+$2.79 [$-$2.68, $+$8.26] & $+$1.34 [$-$3.05, $+$5.74] & $-$0.46 [$-$3.87, $+$2.94] \\
FA on gated & $-$2.49 [$-$8.98, $+$4.00] & $-$0.34 [$-$6.55, $+$5.87] & $+$1.02 [$-$3.77, $+$5.82] \\
Gating on AR & $-$4.11 [$-$10.12, $+$1.91] & $-$0.88 [$-$5.73, $+$3.96] & $+$1.31 [$-$1.73, $+$4.34] \\
\midrule
\multicolumn{4}{l}{\emph{Standard split, EF minus CLEAN (203 target-EC classes)}} \\
EF base & $-$2.17 [$-$5.91, $+$1.57] & $-$3.68 [$-$8.17, $+$0.81] & $-$3.64 [$-$8.47, $+$1.20] \\
EF\,+\,G & $-$0.51 [$-$3.79, $+$2.77] & $-$0.66 [$-$4.43, $+$3.11] & $-$0.86 [$-$5.35, $+$3.62] \\
EF\,+\,G\,+\,FA & $-$0.39 [$-$4.33, $+$3.56] & $+$0.75 [$-$3.24, $+$4.75] & $+$0.18 [$-$4.68, $+$5.05] \\
EF\,+\,G\,+\,AR & $+$1.34 [$-$1.48, $+$4.16] & $+$1.68 [$-$1.80, $+$5.16] & $+$0.99 [$-$3.39, $+$5.37] \\
EF\,+\,G\,+\,AR\,+\,FA & $+$2.08 [$-$0.50, $+$4.65] & $+$0.94 [$-$2.53, $+$4.41] & $+$1.48 [$-$2.51, $+$5.46] \\
\bottomrule
\end{tabular}
\tabnote{Intervals combine target-EC cluster resampling (10{,}000 resamples of the 222 MechSplit or 203 standard-split test classes) with run-to-run training variance. Bold: interval excludes zero. CLEAN is four runs per split. No multiplicity correction. Component contrasts from \texttt{reports/jbhi\_revision/combined\_interval\_results.csv}; contrasts with CLEAN from \texttt{reports/clean\_baseline/retrains/combined\_interval\_clean4\_mechsplit.csv} and \texttt{reports/clean\_baseline/retrains/combined\_interval\_clean4\_standard.csv}.}
\end{table}

\section{Cofactor ablation}
\label{sec:supp_cofactor_ablation}
Table~\ref{tab:cofactor-contrasts} gives every contrast of the pre-registered cofactor ablation on MechSplit (five arms, ten seeds each), discussed in the main text (Results, pre-registered cofactor ablation). The protocol is in \path{scripts/cofstudy/PROTOCOL.md}; per-run outputs and contrasts are in \path{reports/cofactor_study/final/}.

\begin{table}[!ht]
\centering
\caption{Cofactor ablation on MechSplit: all contrasts at the three EC levels}
\label{tab:cofactor-contrasts}
\small
\begin{tabular}{lrrccrrrc}
\toprule
Contrast & $\Delta$ (pp) & SD & Paired 95\% CI & Cluster 95\% CI & $t$ & $p$ & $p_{\mathrm{Holm}}$ & Pos. \\
\midrule
\multicolumn{9}{l}{\textit{EC level L1}}\\
on $-$ zero & +2.28 & 3.71 & [$-$0.37, +4.94] & [$-$1.27, +6.26] & +1.94 & 0.084 & 0.084 & 7/10\\
on $-$ shuffle & +0.22 & 4.34 & [$-$2.88, +3.32] & [$-$3.89, +4.38] & +0.16 & 0.875 & 1.000 & 5/10\\
on $-$ off & +2.92 & 6.79 & [$-$1.94, +7.78] & [$-$2.12, +8.40] & +1.36 & 0.207 & 1.000 & 6/10\\
zero $-$ off & +0.64 & 4.34 & [$-$2.47, +3.74] & [$-$3.27, +4.90] & +0.46 & 0.654 & 1.000 & 5/10\\
shuffle $-$ zero & +2.06 & 2.05 & [+0.60, +3.53] & [$-$0.25, +4.43] & +3.18 & 0.011 & 0.067 & 9/10\\
noleak $-$ zero & +1.56 & 4.39 & [$-$1.58, +4.71] & [$-$1.95, +5.55] & +1.12 & 0.290 & 1.000 & 6/10\\
on $-$ noleak & +0.72 & 2.33 & [$-$0.94, +2.38] & [$-$2.49, +4.25] & +0.98 & 0.354 & 1.000 & 7/10\\
\addlinespace
\multicolumn{9}{l}{\textit{EC level L2}}\\
on $-$ zero & +0.24 & 2.52 & [$-$1.56, +2.04] & [$-$2.44, +3.01] & +0.30 & 0.770 & 1.000 & 5/10\\
on $-$ shuffle\textsuperscript{a} & $-$0.68 & 2.15 & [$-$2.22, +0.86] & [$-$3.06, +1.64] & $-$1.00 & 0.343 & -- & 4/10\\
on $-$ off\textsuperscript{a} & +1.17 & 3.89 & [$-$1.61, +3.95] & [$-$2.16, +5.10] & +0.95 & 0.367 & -- & 6/10\\
zero $-$ off\textsuperscript{a} & +0.93 & 2.38 & [$-$0.77, +2.63] & [$-$1.75, +3.73] & +1.24 & 0.247 & -- & 7/10\\
shuffle $-$ zero\textsuperscript{a} & +0.92 & 1.93 & [$-$0.46, +2.30] & [$-$1.11, +2.98] & +1.51 & 0.165 & -- & 9/10\\
noleak $-$ zero\textsuperscript{a} & $-$0.14 & 2.97 & [$-$2.27, +1.98] & [$-$2.77, +2.31] & $-$0.15 & 0.884 & -- & 5/10\\
on $-$ noleak\textsuperscript{a} & +0.38 & 2.48 & [$-$1.40, +2.16] & [$-$2.17, +3.45] & +0.48 & 0.640 & -- & 6/10\\
\addlinespace
\multicolumn{9}{l}{\textit{EC level L3}}\\
on $-$ zero & $-$0.00 & 1.57 & [$-$1.12, +1.12] & [$-$1.61, +1.45] & $-$0.01 & 0.993 & 1.000 & 7/10\\
on $-$ shuffle\textsuperscript{a} & +0.06 & 1.51 & [$-$1.02, +1.14] & [$-$1.42, +1.56] & +0.13 & 0.900 & -- & 3/10\\
on $-$ off\textsuperscript{a} & +0.04 & 1.91 & [$-$1.32, +1.41] & [$-$1.75, +1.87] & +0.07 & 0.947 & -- & 3/10\\
zero $-$ off\textsuperscript{a} & +0.05 & 1.56 & [$-$1.07, +1.16] & [$-$1.48, +1.66] & +0.09 & 0.928 & -- & 4/10\\
shuffle $-$ zero\textsuperscript{a} & $-$0.07 & 1.35 & [$-$1.03, +0.90] & [$-$1.37, +1.08] & $-$0.16 & 0.879 & -- & 7/10\\
noleak $-$ zero\textsuperscript{a} & $-$0.52 & 1.01 & [$-$1.24, +0.21] & [$-$2.11, +0.88] & $-$1.62 & 0.141 & -- & 5/10\\
on $-$ noleak\textsuperscript{a} & +0.51 & 1.21 & [$-$0.35, +1.38] & [$-$0.80, +2.00] & +1.34 & 0.214 & -- & 7/10\\
\bottomrule
\end{tabular}
\tabnote{Differences are in percentage points, paired by seed ($n=10$). The paired interval is a
two-sided 95\% $t$ interval over the ten per-seed differences; the cluster interval
additionally resamples target-EC clusters ($222$ clusters, $10{,}000$ draws). Holm
adjustment is within the pre-registered families: the six level-1 contrasts other than
the primary, and on $-$ zero at levels 2 and 3. The primary contrast (on $-$ zero at
level 1) is reported unadjusted. Positive counts are seeds with a difference above zero.}

\vspace{2pt}
\footnotesize\raggedright
\textsuperscript{a}Exploratory: the pre-registered protocol specifies levels 2 and 3 only
for on $-$ zero, so these twelve rows carry no Holm adjustment and are reported for
completeness. None is nominally significant.
\end{table}

\section{Training hyperparameters}
\label{sec:supp_hparams}
Table~\ref{tab:supp_hparams} lists the values shared by all 36 sweep configurations (17 standard, 19 MechSplit), read from each run's configuration file under \path{reports/ablation_sweep_standard/} and \path{reports/ablation_sweep_mechsplit/}. Configurations differ in the components they enable (fusion type, AR head, ForgeAS inputs), in training budget (Section~\ref{sec:supp_convergence}) and, in exploratory configurations that the main-text tables do not report, in the loss or training scheme (sigmoid BCE, an evidential loss, an auxiliary contrastive loss with weight 0.1 or 0.3, a second training stage).
\begin{table}[!ht]
\centering\footnotesize
\caption{Training hyperparameters shared by all sweep configurations}
\label{tab:supp_hparams}
\begin{tabular}{ll}
\toprule
Optimizer & AdamW, weight decay $10^{-4}$, gradient clipping 1.0 \\
Learning rate & $10^{-4}$ peak; 500 linear warm-up steps, cosine decay to $10^{-6}$ \\
Batch size & 16, gradient accumulation 4 (effective 64) \\
Validation & 10\% of the training partition, early stopping (Section~\ref{sec:supp_convergence}) \\
Classification loss & focal, $\gamma=2$, $\alpha=0.25$ (main-text rows); label smoothing 0.1 on the flat classifier \\
AR head loss & $0.4\,\mathcal{L}_{\text{local}} + 0.6\,\mathcal{L}_{\text{global}}$ \\
Model width & $d=256$, 4 attention heads, 1 GearNet message-passing step \\
Dropout & fusion 0.2, classifier 0.1; ForgeAS branch zeroed per sample with $p=0.15$ \\
\bottomrule
\end{tabular}
\end{table}

\section{Cost of selecting configurations on the test set}
\label{sec:supp_selection}
The reported MechSplit configuration is the best of 19 on the full test set. To bound what that choice is worth, we repeated it on ten random splits of the 6{,}309 test proteins: one of six configurations (EF base, EF\,+\,G, EF\,+\,G\,+\,FA, EF\,+\,AR, EF\,+\,AR\,+\,FA(sc), EF\,+\,G\,+\,AR\,+\,FA) was chosen by 3-seed acc$_{\text{L1}}$ on 2{,}000 proteins and scored on the remaining 4{,}309, from saved per-protein predictions, without retraining. EF\,+\,AR\,+\,FA(sc) was chosen in all ten splits; its held-out margin over CLEAN averaged $+$6.85\,pp (range $+$6.56 to $+$7.08), against $+$6.96\,pp on the full test set, so selection among these six is worth about 0.1\,pp. The other 13 configurations were not candidates, so this does not bound selection over all 19 (\path{reports/selection_split/mechsplit_selection_protocol.json}).


\begin{thebibliography}{10}
\providecommand{\doi}[1]{\url{https://doi.org/#1}}
\bibcommenthead

\bibitem[\protect\citeauthoryear{{Nomenclature Committee of the International
  Union of Biochemistry and Molecular Biology}}{1992}]{webb1992enzyme}
{Nomenclature Committee of the International Union of Biochemistry and
  Molecular Biology}.
\newblock Enzyme Nomenclature 1992.
\newblock San Diego: Academic Press; 1992.

\bibitem[\protect\citeauthoryear{{The UniProt
  Consortium}}{2025}]{uniprot2025uc}
{The UniProt Consortium}.
\newblock UniProt: the Universal Protein Knowledgebase in 2025.
\newblock Nucleic Acids Research. 2025;53(D1):D609--D617.
\newblock \doi{10.1093/nar/gkae1010}.

\bibitem[\protect\citeauthoryear{Price et~al.}{2018}]{price2018uc}
Price MN, Wetmore KM, Waters RJ, Callaghan M, Ray J, Liu H, et~al.
\newblock Mutant phenotypes for thousands of bacterial genes of unknown
  function.
\newblock Nature. 2018;557(7706):503--509.
\newblock \doi{10.1038/s41586-018-0124-0}.

\bibitem[\protect\citeauthoryear{Schnoes et~al.}{2009}]{schnoes2009uc}
Schnoes AM, Brown SD, Dodevski I, Babbitt PC.
\newblock Annotation Error in Public Databases: Misannotation of Molecular
  Function in Enzyme Superfamilies.
\newblock PLoS Computational Biology. 2009;5(12):e1000605.
\newblock \doi{10.1371/journal.pcbi.1000605}.

\bibitem[\protect\citeauthoryear{Rembeza and Engqvist}{2021}]{rembeza2021uc}
Rembeza E, Engqvist MKM.
\newblock Experimental and computational investigation of enzyme functional
  annotations uncovers misannotation in the EC 1.1.3.15 enzyme class.
\newblock PLOS Computational Biology. 2021;17(9):e1009446.
\newblock \doi{10.1371/journal.pcbi.1009446}.

\bibitem[\protect\citeauthoryear{Yang et~al.}{2024}]{yang2024care}
Yang J, Mora A, Liu S, Wittmann BJ, Anandkumar A, Arnold FH, et~al.
\newblock {CARE}: a Benchmark Suite for the Classification and Retrieval of
  Enzymes.
\newblock In: Advances in Neural Information Processing Systems. vol.~37; 2024.
  p. 3094--3121.

\bibitem[\protect\citeauthoryear{Capela et~al.}{2025}]{capela2025uc}
Capela J, Zimmermann-Kogadeeva M, Dijk ADJv, de~Ridder D, Dias O, Rocha M.
\newblock Comparative Assessment of Protein Large Language Models for Enzyme
  Commission Number Prediction.
\newblock BMC Bioinformatics. 2025;26(1):68.
\newblock \doi{10.1186/s12859-025-06081-9}.

\bibitem[\protect\citeauthoryear{Yu et~al.}{2023}]{yu2023enzyme}
Yu T, Cui H, Li JC, Luo Y, Jiang G, Zhao H.
\newblock Enzyme function prediction using contrastive learning.
\newblock Science. 2023;379(6639):1358--1363.
\newblock \doi{10.1126/science.adf2465}.

\bibitem[\protect\citeauthoryear{Su et~al.}{2026}]{su2024protrek}
Su J, He Y, You S, Jiang S, Zhou X, Zhang X, et~al.
\newblock A trimodal protein language model enables advanced protein searches.
\newblock Nature Biotechnology. 2026;44(8):1310--1316.
\newblock Published online 2 October 2025. \doi{10.1038/s41587-025-02836-0}.

\bibitem[\protect\citeauthoryear{Zhang et~al.}{2023}]{zhang2023protein}
Zhang Z, Xu M, Jamasb A, Chenthamarakshan V, Lozano A, Das P, et~al.
\newblock Protein representation learning by geometric structure pretraining.
\newblock In: International Conference on Learning Representations; 2023.
  Available from: \url{https://arxiv.org/abs/2203.06125}.

\bibitem[\protect\citeauthoryear{Fischer et~al.}{2010}]{fischer2010ebi}
Fischer JD, Holliday GL, Thornton JM.
\newblock The {CoFactor} database: organic cofactors in enzyme catalysis.
\newblock Bioinformatics. 2010;26(19):2496--2497.
\newblock \doi{10.1093/bioinformatics/btq442}.

\bibitem[\protect\citeauthoryear{Ribeiro et~al.}{2018}]{ribeiro2018mechanism}
Ribeiro AJM, Holliday GL, Furnham N, Tyzack JD, Ferris K, Thornton JM.
\newblock Mechanism and Catalytic Site Atlas ({M-CSA}): a database of enzyme
  reaction mechanisms and active sites.
\newblock Nucleic Acids Research. 2018;46(D1):D618--D623.
\newblock \doi{10.1093/nar/gkx1012}.

\bibitem[\protect\citeauthoryear{Lin et~al.}{2023}]{lin2023evolutionary}
Lin Z, Akin H, Rao R, Hie B, Zhu Z, Lu W, et~al.
\newblock Evolutionary-scale prediction of atomic-level protein structure with
  a language model.
\newblock Science. 2023;379(6637):1123--1130.
\newblock \doi{10.1126/science.ade2574}.

\bibitem[\protect\citeauthoryear{Hekkelman
  et~al.}{2023}]{hekkelman2023alphafill}
Hekkelman ML, de~Vries I, Joosten RP, Perrakis A.
\newblock {AlphaFill}: enriching {AlphaFold} models with ligands and cofactors.
\newblock Nature Methods. 2023;20(2):205--213.
\newblock \doi{10.1038/s41592-022-01685-y}.

\bibitem[\protect\citeauthoryear{Elnaggar et~al.}{2022}]{elnaggar2022prottrans}
Elnaggar A, Heinzinger M, Dallago C, Rehawi G, Wang Y, Jones L, et~al.
\newblock {ProtTrans}: Toward understanding the language of life through
  self-supervised learning.
\newblock IEEE Transactions on Pattern Analysis and Machine Intelligence.
  2022;44(10):7112--7127.
\newblock \doi{10.1109/TPAMI.2021.3095381}.

\bibitem[\protect\citeauthoryear{Dalkiran et~al.}{2018}]{dalkiran2018ecpred}
Dalkiran A, Rifaioglu AS, Martin MJ, Cetin-Atalay R, Atalay V, Do{\u{g}}an T.
\newblock {ECPred}: a tool for the prediction of the enzymatic functions of
  protein sequences based on the {EC} nomenclature.
\newblock BMC Bioinformatics. 2018;19:334.
\newblock \doi{10.1186/s12859-018-2368-y}.

\bibitem[\protect\citeauthoryear{Li et~al.}{2018}]{li2018deepre}
Li Y, Wang S, Umarov R, Xie B, Fan M, Li L, et~al.
\newblock {DEEPre}: sequence-based enzyme {EC} number prediction by deep
  learning.
\newblock Bioinformatics. 2018;34(5):760--769.
\newblock \doi{10.1093/bioinformatics/btx680}.

\bibitem[\protect\citeauthoryear{Sanderson
  et~al.}{2023}]{sanderson2023proteinfer}
Sanderson T, Bileschi ML, Belanger D, Colwell LJ.
\newblock {ProteInfer}, deep neural networks for protein functional inference.
\newblock eLife. 2023;12:e80942.
\newblock \doi{10.7554/eLife.80942}.

\bibitem[\protect\citeauthoryear{Yang et~al.}{2024}]{yu2024cleancontact}
Yang Y, Jerger A, Feng S, Wang Z, Brasfield C, Cheung MS, et~al.
\newblock Improved enzyme functional annotation prediction using contrastive
  learning with structural inference.
\newblock Communications Biology. 2024;7:1690.
\newblock \doi{10.1038/s42003-024-07359-z}.

\bibitem[\protect\citeauthoryear{Dumontet et~al.}{2026}]{chen2026hitec}
Dumontet L, Han SR, Lee JH, Oh TJ, Kang M.
\newblock Trustworthy prediction of enzyme commission numbers using a
  hierarchical interpretable transformer.
\newblock Nature Communications. 2026;17:1146.
\newblock \doi{10.1038/s41467-026-68727-3}.

\bibitem[\protect\citeauthoryear{Rong et~al.}{2025}]{rong2025mapred}
Rong D, Zheng W, Zhong B, Lin Z, Hong L, Liu N.
\newblock Autoregressive enzyme function prediction with multi-scale
  multi-modality fusion.
\newblock Briefings in Bioinformatics. 2025;26(5):bbaf476.
\newblock \doi{10.1093/bib/bbaf476}.

\bibitem[\protect\citeauthoryear{Hayes et~al.}{2025}]{hayes2024esm3}
Hayes T, Rao R, Akin H, Sofroniew NJ, Oktay D, Lin Z, et~al.
\newblock Simulating 500 million years of evolution with a language model.
\newblock Science. 2025;387(6736):850--858.
\newblock \doi{10.1126/science.ads0018}.

\bibitem[\protect\citeauthoryear{Heinzinger
  et~al.}{2024}]{heinzinger2024prostt5}
Heinzinger M, Weissenow K, Gomez~Sanchez J, Henkel A, Mirdita M, Steinegger M,
  et~al.
\newblock Bilingual language model for protein sequence and structure.
\newblock NAR Genomics and Bioinformatics. 2024;6(4):lqae150.
\newblock \doi{10.1093/nargab/lqae150}.

\bibitem[\protect\citeauthoryear{Wang et~al.}{2025}]{wu2025splm}
Wang D, Pourmirzaei M, Abbas UL, Zeng S, Manshour N, Esmaili F, et~al.
\newblock {S-PLM}: Structure-aware protein language model via contrastive
  learning between sequence and structure.
\newblock Advanced Science. 2025;12(5):2404212.
\newblock \doi{10.1002/advs.202404212}.

\bibitem[\protect\citeauthoryear{Gligorijevi{\'c}
  et~al.}{2021}]{gligorijevic2021deepfri}
Gligorijevi{\'c} V, Renfrew PD, Kosciolek T, Leman JK, Berenberg D, Vatanen T,
  et~al.
\newblock Structure-based protein function prediction using graph convolutional
  networks.
\newblock Nature Communications. 2021;12:3168.
\newblock \doi{10.1038/s41467-021-23303-9}.

\bibitem[\protect\citeauthoryear{van~der Weg et~al.}{2025}]{vanderweg2025topec}
van~der Weg K, Merdivan E, Piraud M, Gohlke H.
\newblock {TopEC}: prediction of {Enzyme Commission} classes by {3D} graph
  neural networks and localized {3D} protein descriptor.
\newblock Nature Communications. 2025;16:2737.
\newblock \doi{10.1038/s41467-025-57324-5}.

\bibitem[\protect\citeauthoryear{Wang et~al.}{2025}]{wang2024dpfunc}
Wang W, Shuai Y, Zeng M, Fan W, Li M.
\newblock {DPFunc}: accurately predicting protein function via deep learning
  with domain-guided structure information.
\newblock Nature Communications. 2025;16:70.
\newblock \doi{10.1038/s41467-024-54816-8}.

\bibitem[\protect\citeauthoryear{van Kempen
  et~al.}{2024}]{vanKempen2024foldseek}
van Kempen M, Kim SS, Tumescheit C, Mirdita M, Lee J, Gilchrist CLM, et~al.
\newblock Fast and accurate protein structure search with {Foldseek}.
\newblock Nature Biotechnology. 2024;42:243--246.
\newblock \doi{10.1038/s41587-023-01773-0}.

\bibitem[\protect\citeauthoryear{Zhang et~al.}{2017}]{zhang2017cofactor}
Zhang C, Freddolino PL, Zhang Y.
\newblock {COFACTOR}: improved protein function prediction by combining
  structure, sequence and protein--protein interaction information.
\newblock Nucleic Acids Research. 2017;45(W1):W291--W299.
\newblock \doi{10.1093/nar/gkx366}.

\bibitem[\protect\citeauthoryear{Wang et~al.}{2024}]{wang2024easifa}
Wang X, Yin X, Jiang D, Zhao H, Wu Z, Zhang O, et~al.
\newblock Multi-modal deep learning enables efficient and accurate annotation
  of enzymatic active sites.
\newblock Nature Communications. 2024;15:7348.
\newblock \doi{10.1038/s41467-024-51511-6}.

\bibitem[\protect\citeauthoryear{Liu et~al.}{2026}]{wang2026enzymecage}
Liu Y, Hua C, Xu M, Zeng T, Rao J, Zhang Z, et~al.
\newblock A geometric foundation model for enzyme retrieval with evolutionary
  insights.
\newblock Nature Catalysis. 2026;9(2):148--160.
\newblock \doi{10.1038/s41929-026-01478-y}.

\bibitem[\protect\citeauthoryear{Pan et~al.}{2024}]{pan2024screen}
Pan T, Bi Y, Wang X, Zhang Y, Webb GI, Gasser RB, et~al.
\newblock {SCREEN}: a graph-based contrastive learning tool to infer catalytic
  residues and assess enzyme mutations.
\newblock Genomics, Proteomics \& Bioinformatics. 2024;22(6):qzae094.
\newblock \doi{10.1093/gpbjnl/qzae094}.

\bibitem[\protect\citeauthoryear{Rieger et~al.}{2026}]{riegs2025squidly}
Rieger WJ, Bod{\'e}n M, Arnold F, Mora A.
\newblock Squidly harnesses enzyme functional hierarchy and contrastive
  learning to efficiently predict catalytic residues from sequence.
\newblock eLife. 2026;14:RP108186.
\newblock \doi{10.7554/eLife.108186}.

\bibitem[\protect\citeauthoryear{Hua et~al.}{2024}]{hua2024reactzyme}
Hua C, Zhong B, Luan S, Hong L, Wolf G, Precup D, et~al.
\newblock {ReactZyme}: A Benchmark for Enzyme-Reaction Prediction.
\newblock In: Advances in Neural Information Processing Systems. vol.~37; 2024.
  p. 26415--26442.

\bibitem[\protect\citeauthoryear{Lombardot et~al.}{2019}]{lombardot2019rhea}
Lombardot T, Morgat A, Axelsen KB, Aimo L, Hyka-Nouspikel N, Niknejad A, et~al.
\newblock Updates in {Rhea}: {SPARQLing} biochemical reaction data.
\newblock Nucleic Acids Research. 2019;47(D1):D596--D600.
\newblock \doi{10.1093/nar/gky876}.

\bibitem[\protect\citeauthoryear{Probst et~al.}{2022}]{probst2022reaction}
Probst D, Schwaller P, Reymond JL.
\newblock Reaction classification and yield prediction using the differential
  reaction fingerprint {DRFP}.
\newblock Digital Discovery. 2022;1(2):91--97.
\newblock \doi{10.1039/D1DD00006C}.

\bibitem[\protect\citeauthoryear{Jumper et~al.}{2021}]{jumper2021alphafold}
Jumper J, Evans R, Pritzel A, Green T, Figurnov M, Ronneberger O, et~al.
\newblock Highly accurate protein structure prediction with {AlphaFold}.
\newblock Nature. 2021;596(7873):583--589.
\newblock \doi{10.1038/s41586-021-03819-2}.

\bibitem[\protect\citeauthoryear{Varadi et~al.}{2022}]{varadi2022alphafolddb}
Varadi M, Anyango S, Deshpande M, Nair S, Natassia C, Yordanova G, et~al.
\newblock {AlphaFold} Protein Structure Database: massively expanding the
  structural coverage of protein-sequence space with high-accuracy models.
\newblock Nucleic Acids Research. 2022;50(D1):D439--D444.
\newblock \doi{10.1093/nar/gkab1061}.

\bibitem[\protect\citeauthoryear{Vaswani et~al.}{2017}]{vaswani2017attention}
Vaswani A, Shazeer N, Parmar N, Uszkoreit J, Jones L, Gomez AN, et~al.
\newblock Attention is all you need.
\newblock In: Advances in Neural Information Processing Systems. vol.~30; 2017.
  Available from: \url{https://arxiv.org/abs/1706.03762}.

\bibitem[\protect\citeauthoryear{Steinegger and
  S{\"o}ding}{2017}]{steinegger2017mmseqs2}
Steinegger M, S{\"o}ding J.
\newblock {MMseqs2} enables sensitive protein sequence searching for the
  analysis of massive data sets.
\newblock Nature Biotechnology. 2017;35(11):1026--1028.
\newblock \doi{10.1038/nbt.3988}.

\bibitem[\protect\citeauthoryear{Lin et~al.}{2017}]{lin2017focal}
Lin TY, Goyal P, Girshick R, He K, Doll{\'a}r P.
\newblock Focal loss for dense object detection.
\newblock In: Proceedings of the IEEE International Conference on Computer
  Vision; 2017. p. 2999--3007.

\bibitem[\protect\citeauthoryear{Song et~al.}{2024}]{song2024graphec}
Song Y, Yuan Q, Chen S, Zeng Y, Zhao H, Yang Y.
\newblock Accurately predicting enzyme functions through geometric graph
  learning on {ESMFold}-predicted structures.
\newblock Nature Communications. 2024;15:8180.
\newblock \doi{10.1038/s41467-024-52533-w}.

\end{thebibliography}
\end{document}